\documentclass[10pt,twocolumn,letterpaper]{article}

\usepackage[pagenumbers]{cvpr}

\usepackage{float}
\usepackage{multirow}
\usepackage{pifont}
\usepackage{algorithm}
\usepackage{listings}

\definecolor{algcomment}{RGB}{67,128,126}
\definecolor{algfunc}{RGB}{218,52,137}
\lstdefinestyle{navalgo}{
    language=Python,
    basicstyle=\ttfamily\small,
    keywordstyle=\bfseries,
    commentstyle=\color{algcomment},
    emph={subtask_decompose,terminated,observe,region_recognize,
        front_views,capture_panorama,match_region,update_graph,
        action_predict,text,target_visible,execute},
    emphstyle=\color{algfunc},
    showstringspaces=false,
    columns=fullflexible,
    keepspaces=true,
    frame=none,
    numbers=none,
    xleftmargin=0pt,
    aboveskip=6pt,
    belowskip=4pt,
    breaklines=true
}

\usepackage{microtype}

\definecolor{cvprblue}{rgb}{0.21,0.49,0.74}
\usepackage[pagebackref,breaklinks,colorlinks,allcolors=cvprblue]{hyperref}

\def\confName{CVPR}
\def\confYear{2027}

\title{\textit{NavInOne}: Joint Capability Learning for Sequential Multi-Object Navigation}
\hypersetup{
  pdftitle={\thetitle},
  pdfauthor={Jing Zuo, Hongcan Xiao, Wanqi Yin, Beichen Wen, Oscar Qian,
             Liang Pan, Lei Yang, Zhongang Cai, Yonggang Qi}
}

\author{%
  Jing Zuo\textsuperscript{1,2,*}\quad
  Hongcan Xiao\textsuperscript{1,2,*}\quad
  Wanqi Yin\textsuperscript{2,\ddag}\quad
  Beichen Wen\textsuperscript{3}\quad
  Oscar Qian\textsuperscript{4,2}\\[2pt]
  Liang Pan\textsuperscript{3}\quad
  Lei Yang\textsuperscript{2}\quad
  Zhongang Cai\textsuperscript{2,\dag}\quad
  Yonggang Qi\textsuperscript{1,\dag}\\[4pt]
  \normalsize
  \textsuperscript{1} Beijing University of Posts and Telecommunications\qquad
  \textsuperscript{2} SenseTime Research\\
  \normalsize
  \textsuperscript{3} ACE Robotics\qquad
  \textsuperscript{4} Nanyang Technological University\\[2pt]
  \small
  * Equal contribution\qquad
  \dag\ Corresponding authors\qquad
  \ddag\ Project Leader%
}

\makeatletter
\patchcmd{\@maketitle}{\vskip .375in}{\vskip 0pt}{}{}
\patchcmd{\@maketitle}{\vspace*{24pt}}{\vspace*{10pt}}{}{}
\patchcmd{\@maketitle}{\vspace*{12pt}}{\vspace*{2pt}}{}{}

\apptocmd{\@maketitle}{%
  \noindent\begin{minipage}{\textwidth}
    \centering
    \captionsetup{hypcap=false}
    \includegraphics[width=0.993\linewidth]{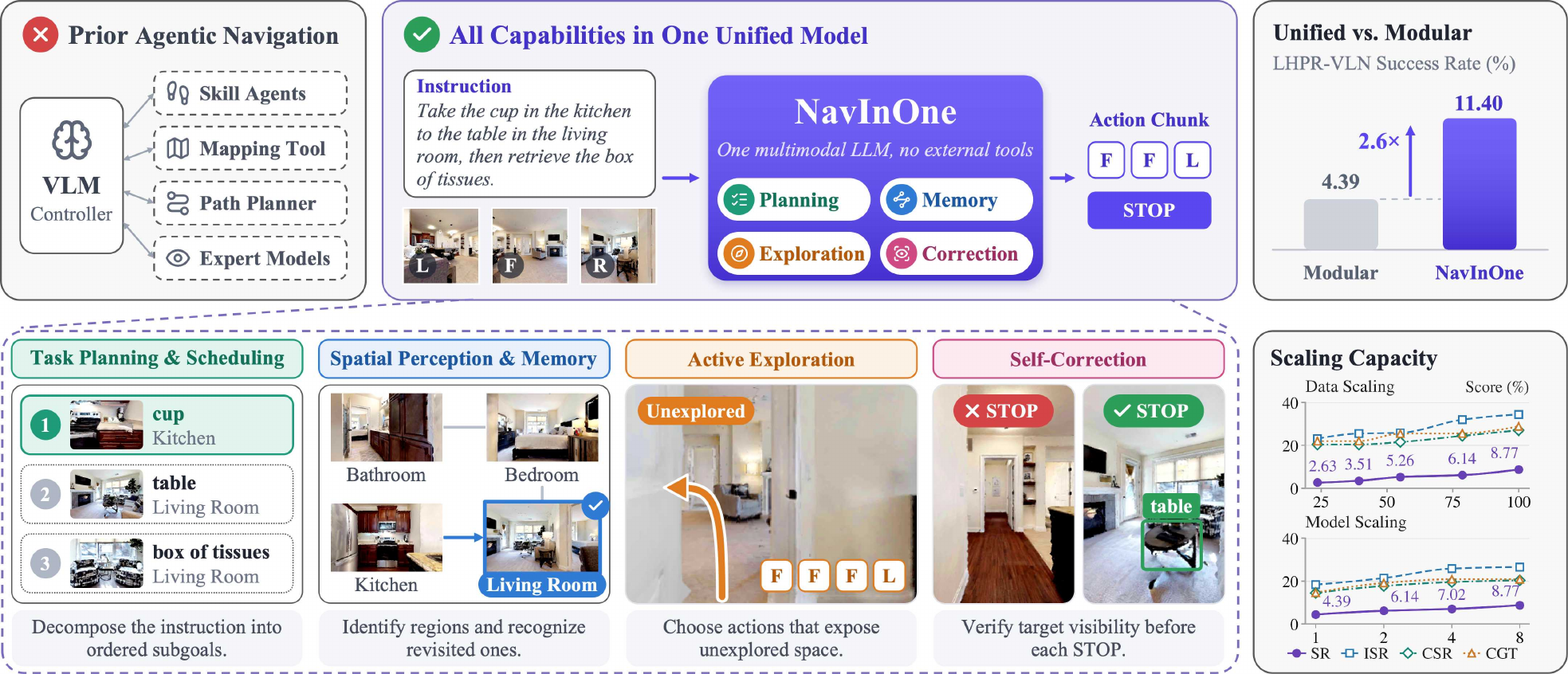}
    \captionof{figure}{\textbf{All-in-one agentic navigation.} \textit{NavInOne} internalizes navigation capabilities in a single multimodal model and achieves 2.6$\times$ the success rate of its modular variant on \textit{LHPR-VLN}. Scaling studies show gains with larger models and more training data.}
    \label{fig:teaser}
  \end{minipage}\par
  \vspace{13pt}
}{}{\PackageError{navinone}{Failed to insert the teaser}{}}
\makeatother

\begin{document}
\maketitle
\begin{abstract}
Completing a sequence of object searches requires more than choosing the next movement: an agent must carry useful experience from one search to the next and decide whether each target has been reached. Learning these decisions separately can overlook their dependence on the same evolving observations and task context.
We present \textit{NavInOne}, an all-in-one agentic navigation framework built around joint supervision of action selection, spatial understanding, goal organization, and completion assessment. These capabilities share a single multimodal model, whose predictions guide subsequent searches through persistent spatial memory and a visual check before each proposed stop is accepted. A runtime harness maintains this memory and task state and executes the model's decisions. For training, we develop \textit{NavInOne-Spatial}: 19,977 exploration trajectories spanning 212 spatially annotated indoor scenes, paired with five question--answer tasks that connect exploratory behavior with spatial and task-level judgments. On LHPR-VLN, joint training yields 11.40\% full-episode success versus 4.39\% for separately trained capability-specific models operating within the same harness, a 2.6$\times$ success rate. NavInOne outperforms the strongest evaluated LHPR-VLN baseline by 6.14\% and MOPA by 7.81\%--12.57\% across four MultiON 2.0 settings.
Experiments with larger models and additional training data also yield higher full-episode success. These findings highlight the potential of joint capability learning for long-horizon, multi-goal navigation. Code and data will be released.
\end{abstract}

\section{Introduction}

Following an instruction to completion is a central goal of Vision-and-Language Navigation (VLN).
Sequential multi-object navigation extends this goal across a series of searches, requiring an agent to find and reach ordered targets in a shared environment~\cite{wani2020multion,raychaudhuri2024mopa,song2025lhvln}. To support such behavior, existing methods learn actions from visual observations and language~\cite{zheng2024towards}, use reasoning to organize goals~\cite{song2025lhvln}, or coordinate specialized models and external skills~\cite{chen2025affordances,ma2026breaking,xin2026agentvln}. Despite these advances, reliable completion remains challenging over long horizons, where spatial knowledge must persist across goals and errors can affect subsequent stages~\cite{song2025lhvln,xin2026agentvln}. The problem is therefore how to learn and coordinate navigation capabilities so that they support the entire goal sequence.

Two coupled challenges underlie this problem. \emph{(i) Decisions must remain grounded in accumulating experience.} Under partial observability, an agent must explore to acquire evidence while preserving spatial knowledge for later searches~\cite{marza2023multi,raychaudhuri2024mopa}.
For example, an agent searching for a sofa may pass through a kitchen. If the next goal is a refrigerator, remembering where the kitchen was can guide the next search. Moreover, the complete instruction is given once, with no ground-truth subgoal-success feedback during execution. The agent must therefore use its observations both to guide search and to assess when to advance, linking spatial memory with autonomous task progression~\cite{song2025lhvln}.
\emph{(ii) The decisions that produce and use this evidence are interdependent.} Exploration determines what the agent observes, spatial judgments determine how those observations enter memory, and memory and task state guide subsequent actions. Although explicit orchestration connects these capabilities during execution~\cite{ma2026breaking,xin2026agentvln}, independently trained components do not share parameter updates from their complementary supervision. These dependencies motivate our central question: \emph{can jointly learning the capabilities that acquire, retain, and act on evidence improve full-sequence navigation success?}

To investigate this question, we introduce \textit{NavInOne}, an all-in-one agentic navigation framework that jointly learns to explore, remember, organize goals, and reassess stopping decisions. Our core idea is to learn navigation actions together with the judgments that establish their spatial and task context, then use those judgments throughout execution. This allows complementary supervision to shape a shared model while keeping its actions informed by accumulated experience and visual evidence. Specifically, a single multimodal model learns subgoal decomposition, semantic region identification, region-instance association, action prediction, and visual stop verification through a common language-modeling objective. During navigation, a runtime harness records the model's spatial judgments in a persistent topology, making prior experience available to action prediction even as goals change. Before advancing to the next goal, the same model checks its proposed stop against recent observations and resumes action prediction if the check rejects the proposal. Meanwhile, the harness maintains memory and execution state and applies the model's decisions. Together, joint training and this execution loop bring spatial understanding, task organization, and completion assessment into sustained navigation.

Realizing this idea requires training data that connect exploratory actions with the judgments supporting them. Navigation trajectories alone do not directly provide the full combination of supervision needed here: how to search before a target is visible, how to associate observations with previously visited regions, and how to assess evidence for task progression. We therefore construct \textit{NavInOne-Spatial}, comprising 212 spatially annotated indoor scenes and 19,977 Depth-First Search (DFS)-guided exploration trajectories. To teach search under incomplete information, we collect DFS-guided demonstrations that include exploration before target discovery. To make the resulting experience reusable, we annotate region instances and their connectivity, allowing supervision to distinguish a revisit from entry into another room of the same category. From these sources, we derive five complementary Question--Answer (QA) tasks for action prediction, subgoal decomposition, region identification, same-region judgment, and target visibility judgment. These tasks place exploration, spatial association, and task progression within a common training format, providing the supervision needed to learn the interdependent capabilities jointly.

Our contributions are threefold.
(i) We introduce \textit{NavInOne}, which jointly learns navigation actions and their supporting judgments in a single multimodal model and uses spatial memory and visual stop verification to guide execution across successive goals.
(ii) We construct \textit{NavInOne-Spatial}, combining exploration demonstrations, spatial instance annotations, and five complementary QA tasks to supervise how an agent acquires evidence, retains spatial experience, and assesses task progression.
(iii) We demonstrate improved full-sequence success on LHPR-VLN~\cite{song2025lhvln} and MultiON 2.0~\cite{raychaudhuri2024mopa}, exceeding the strongest evaluated LHPR-VLN baseline by 6.14\% and MOPA by 7.81\%--12.57\% across four MultiON settings. On LHPR-VLN, the shared model achieves 11.40\% success compared with 4.39\% for independently trained capability-specific models using the same harness, validating joint capability learning. Moreover, scaling studies show consistent gains in full-episode success as model size and training data increase.
\section{Related Work}
\subsection{Vision-and-Language Navigation}
R2R~\cite{anderson2018vln} and RxR~\cite{ku2020rxr} study instruction-following navigation, where agents follow natural-language route descriptions to a destination.
VLN in Continuous Environments (VLN-CE)~\cite{krantz2020vlnce} extends this task to low-level action execution without predefined navigation graphs.
Object-goal benchmarks such as REVERIE~\cite{qi2020reverie} and SOON~\cite{zhu2021soon} require agents to search for object instances specified by language descriptions.
Recent work increasingly addresses long-horizon, multi-stage navigation.
MultiON~\cite{wani2020multion} and MultiON~2.0~\cite{raychaudhuri2024mopa} extend object search to ordered goal sequences, while GOAT-Bench~\cite{khanna2024goatbench} supports successive goals specified by category, description, or image.
LHPR-VLN~\cite{song2025lhvln} studies planning and decision consistency across consecutive subtasks.

NaviLLM~\cite{zheng2024towards} and Uni-NaVid~\cite{zhang2025uninavid} learn end-to-end policies for multiple navigation tasks.
To retain observation history, StreamVLN~\cite{wei2026streamvln} uses streaming context and JanusVLN~\cite{zeng2026janusvln} maintains semantic and geometric memories.
SimpleVLN~\cite{hong2026simplevln} combines bounded memory with staged training of a native multimodal model.
Reasoning-based methods such as NavCoT~\cite{lin2025navcot} and NavGPT-2~\cite{zhou2024navgpt2} couple intermediate reasoning with action prediction.
EvolveNav~\cite{lin2026evolvenav} uses self-reflective training and OctoNav-R1~\cite{gao2026octonav} uses reinforcement learning to refine navigation reasoning.
Aux-Think~\cite{wang2025auxthink} and FantasyVLN~\cite{zuo2026fantasyvln} train with reasoning supervision but predict actions directly at inference, with FantasyVLN incorporating visual and multimodal reasoning.
AwareVLN~\cite{guo2026awarevln} models spatial state and task progress, and LookStep~\cite{yu2026lookstep} combines future-state prediction with selective memory.
Hydra-Nav~\cite{wang2026hydranav} adaptively switches between planning and execution, and VerNav~\cite{wang2026vernav} reduces latency through candidate-action verification and on-demand generation.
Reliable execution across successive goals remains challenging.
We focus on agentic navigation, which coordinates planning, memory, and execution feedback to support long-horizon, multi-stage tasks.

\subsection{Agentic Navigation Methods}
Zero-shot agentic methods coordinate pretrained models without navigation-specific training.
DiscussNav~\cite{long2024discuss} consults specialized vision and language models, while AO-Planner~\cite{chen2025affordances} uses separate models for affordance-based path generation and high-level path selection.
In ProFocus~\cite{xue2026profocus}, a reasoning agent queries a perception model for task-relevant information.
MiC~\cite{qiao2023march} and VLN-Copilot~\cite{qiao2024copilot} pair Large Language Model (LLM)-generated guidance with learned navigation policies.
SkillNav~\cite{ma2026breaking} trains specialized navigation models and uses a Vision-Language Model (VLM) to select skills for each subgoal.
AgentVLN~\cite{xin2026agentvln} consolidates high-level reasoning and skill invocation in a single fine-tuned VLM, but delegates geometric mapping and path planning to an external skill library.
Our \textit{NavInOne} jointly learns core navigation capabilities in a single multimodal model and performs agentic multi-object navigation without external tool calls.

\section{Method}
\label{sec:method}

\begin{figure*}[t]
    \centering
    \includegraphics[width=\textwidth]{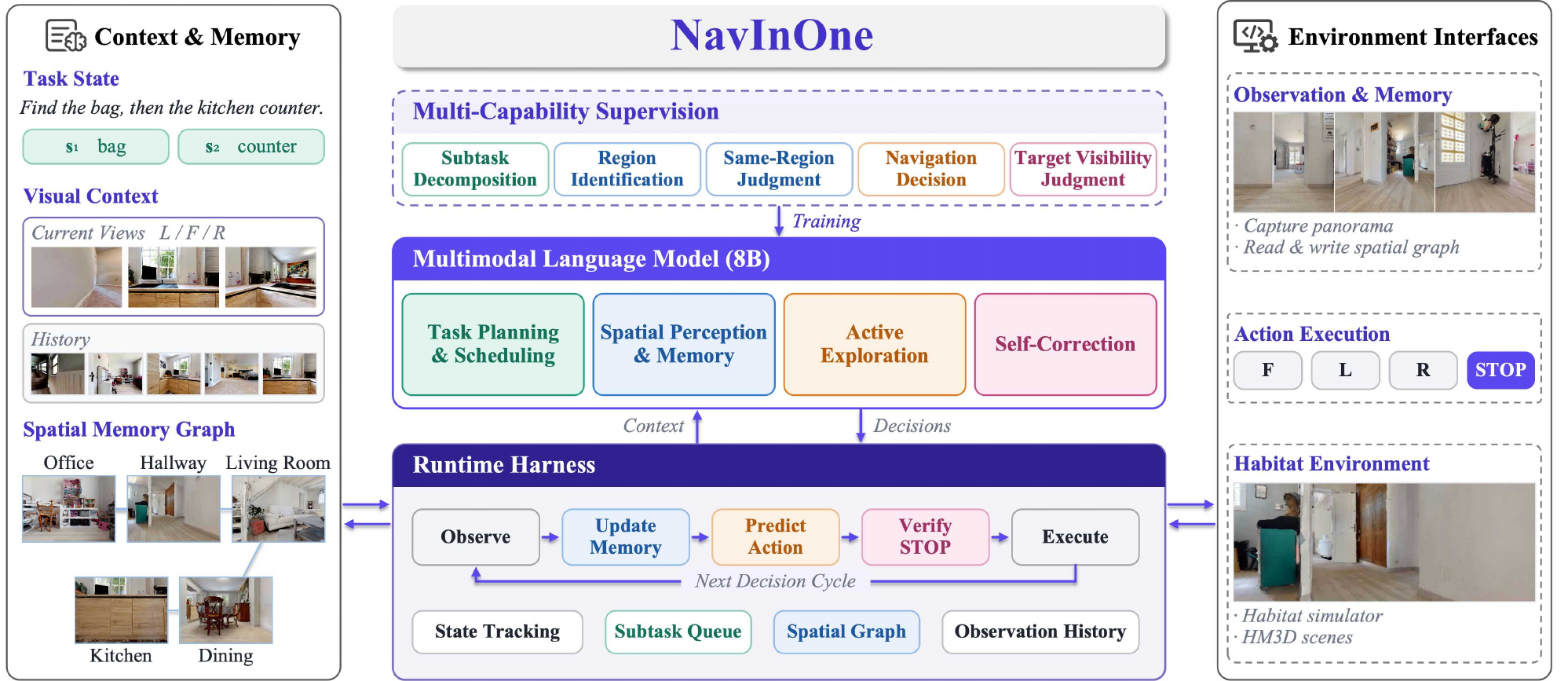}
    \caption{\textbf{\textit{NavInOne} framework.} A single multimodal model jointly learns navigation actions and the judgments used to organize goals, build spatial memory, and check stopping proposals. A runtime harness maintains memory and task state and applies these decisions during navigation.}
    \label{fig:framework}
\end{figure*}

\subsection{Task Formulation and Framework Overview}
\label{sec:method-overview}

A natural-language instruction $\mathcal{I}$ specifies the ordered object goals and is given in full once at episode initialization.
At environment step $t$, the agent receives three egocentric RGB views $o_t=(o_t^{\mathrm{left}},o_t^{\mathrm{front}},o_t^{\mathrm{right}})$.
For spatial association, the interface also provides a panorama $P_t$ of 12 RGB views captured at $30^\circ$ intervals without navigation actions.
At each decision point, the model predicts an action chunk $\mathbf{a}_t\in\mathcal{A}^{L_t}$ with $1\leq L_t\leq 5$, where $\mathcal{A}$ includes forward motion, left and right turns, and $\mathtt{STOP}$.
Executing $\mathtt{STOP}$ ends the current subgoal regardless of success and advances to the next subgoal or ends the episode if none remain.
Exhausting the action budget also ends the episode.
Subgoal success is evaluated using a distance threshold, but the agent receives no success feedback, new goal instructions, or transition notifications.

As shown in Fig.~\ref{fig:framework}, \textit{NavInOne} jointly trains a single multimodal model $\pi_\theta$ to decompose instructions into ordered subgoals, identify and associate regions, predict actions, and verify proposed stops from visual observations.
A runtime harness uses the spatial judgments to update persistent memory $M_t$, tracks the ordered subgoal sequence $S=[s_1,\ldots,s_K]$ and active subgoal $s_k$, and executes the model's decisions.

\subsection{Joint Capability Learning}
\label{sec:capability-learning}

We jointly train $\pi_\theta$ on five QA tasks: action prediction, subgoal decomposition, semantic region identification, same-region judgment, and target visibility judgment.
Table~\ref{tab:capability-supervision} specifies the inputs, outputs, and execution roles of these five QA tasks.
All tasks share a multimodal conversational interface with task-specific prompts.

We form a training mixture $\mathcal{D}_{\mathrm{mix}}$ from the supervision in Sec.~\ref{sec:data-construction}, with equal effective sampling weight for the LHPR-VLN and MultiON task sources and task-specific sampling rates for the five QA types.
We freeze the visual encoder and train the language model and multimodal projection.
The effective task proportions and optimization settings are specified in the experimental setup.
For an input--answer pair $(x,y)$, we minimize the causal language-modeling objective
\begin{equation}
    \mathcal{L}(\theta)
    = -\mathbb{E}_{(x,y)\sim\mathcal{D}_{\mathrm{mix}}}
    \sum_{j=1}^{|y|}
    \log \pi_\theta(y_j\mid x,y_{<j}),
    \label{eq:joint-training}
\end{equation}
where $x$ contains the task prompt and its visual and textual context, and $y$ is the supervised response.

\subsection{Spatial Memory and Action Prediction}
\label{sec:closed-loop-navigation}
\label{sec:spatial-memory}

\paragraph{Region association and memory updates.}
Spatial memory tracks both semantic categories and region instances.
At each action-chunk boundary, the model first identifies the current semantic region from the current three-view observation and recent visual history.
It then compares the current panorama with stored panoramas of candidate regions in that category, using surrounding visual context to distinguish instances despite changes in observation position.
The harness associates the observation with an existing node or creates a new node, and records transitions between distinct visited regions as edges.
The resulting memory $M_t$ contains region identities and semantic categories, observed connections, and reference panoramas, and persists across subgoals.

\paragraph{Actions conditioned on spatial experience.}
At inference time, the shared model predicts an action chunk from the current subgoal $s_k$, current observation $o_t$, historical front-view images $H_t$, and textual spatial memory:
\begin{equation}
    \mathbf{a}_t \sim
    \pi_\theta\!\left(
        \cdot\mid s_k,o_t,H_t,\operatorname{Text}(M_t)
    \right).
    \label{eq:memory-conditioned-policy}
\end{equation}
The memory text records the current region, explored regions and their connections, and the sequence of visited regions.
DFS-guided demonstrations supervise exploratory actions before target discovery as well as target-directed actions, as described in Sec.~\ref{sec:data-construction}.
The harness executes the predicted actions sequentially, subject to stop verification in Sec.~\ref{sec:task-progression}.
New observations and updated memory inform the next decision.

\begin{figure*}[t]
    \centering
    \includegraphics[width=\textwidth]{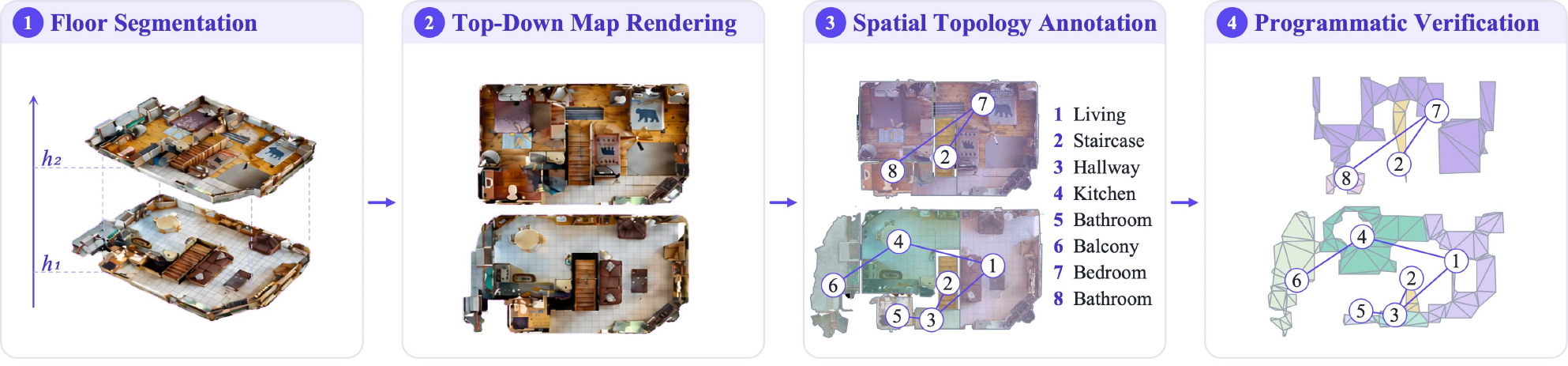}
    \caption{\textbf{Spatial topology annotation.} Floor segmentation, top-down rendering, region and connectivity annotation, and navigation-mesh verification.}
    \label{fig:topology-annotation}
\end{figure*}

\subsection{Goal Organization and Visual Stop Verification}
\label{sec:task-progression}

\paragraph{Goal initialization.}
At episode initialization, $\pi_\theta$ converts the complete instruction $\mathcal{I}$ into the ordered subgoal sequence $S=[s_1,\ldots,s_K]$.
The harness retains this sequence and the active subgoal $s_k$, which conditions action prediction and stopping checks.

\paragraph{Checking a proposed stop.}
Immediately before a proposed $\mathtt{STOP}$ is executed, the same model checks target visibility for the current subgoal.
Verification uses three-view observations from up to five recent timesteps, including the current observation after any preceding actions in the chunk have been executed.
The model identifies the target object and judges whether it appears in any supplied view.
On rejection, the harness discards the remaining action buffer and requests a new action chunk.
If the model confirms target presence, the harness executes $\mathtt{STOP}$ and advances to the next subgoal, if any, retaining spatial memory.
Visibility in a recent image does not establish that the current position meets the evaluator's distance threshold.
Algorithm~\ref{alg:navinone-harness} in the appendix summarizes the runtime procedure.

\subsection{NavInOne-Spatial: Joint Supervision}
\label{sec:data-construction}

\paragraph{Spatial annotation and exploration trajectories.}
We construct \textit{NavInOne-Spatial} from 212 indoor scenes: 126 from HM3D~\cite{ramakrishnan2021hm3d} and 86 from MP3D~\cite{chang2017matterport3d}.
The training scenes exclude those used by the LHPR-VLN and MultiON test tasks.
On floor-level top-down views, we manually annotate semantic region instances and their spatial extents.
We associate these annotations with the navigation mesh and derive a region-level topology graph whose edges encode traversable adjacency, as illustrated in Fig.~\ref{fig:topology-annotation}.
Instance labels distinguish regions of the same semantic category, such as two bedrooms in one scene.
We collect 19,977 exploration trajectories through DFS-guided traversal of this annotated topology, including movement through previously unvisited regions before target discovery.
We also associate panoramic observations from different positions with their region instances to supervise recognition of previously visited places.

\paragraph{Action and goal supervision.}
We slice exploration trajectories into action-prediction examples whose answers are subsequent chunks of at most five actions.
Inputs combine the current subgoal, visual context, and a textual memory snapshot constructed from the annotated trajectory up to that point.
Training memory comes from trajectory annotations.
During navigation, the harness builds memory from model predictions, as described in Sec.~\ref{sec:spatial-memory}.
Subgoal-decomposition answers use the ordered atomic goals recorded in task metadata.

\paragraph{Region identification and association.}
Region-identification answers are the annotated semantic categories of trajectory observations.
Same-region judgment uses panoramas from different positions within one region instance as positive pairs and panoramas from distinct instances of the same semantic category as negative pairs.

\paragraph{Weak supervision for target visibility.}
Target-visibility examples pair the current subgoal with up to five consecutive three-view observations and supervise target identification and visibility in any supplied view.
Completion timing provides a weak proxy for visibility.
Windows near a successful $\mathtt{STOP}$ in the collected trajectories receive positive labels, earlier windows receive negative labels, and an intermediate temporal band is excluded.

\section{Experiments}

\subsection{Experimental Setup}

\paragraph{Benchmarks and Metrics.}
We evaluate \textit{NavInOne} on LHPR-VLN~\cite{song2025lhvln} and MultiON~2.0~\cite{raychaudhuri2024mopa}, two representative benchmarks for sequential multi-object navigation.
Both require agents to find multiple objects in order over long horizons, testing how well models coordinate exploration, spatial memory, and task progression.
For LHPR-VLN, we use \textit{LHPR-VLN-114}, which retains 114 of the 205 test episodes after excluding those with any annotated target not visible at its ground-truth endpoint (see Appendix~\ref{sec:lhpr-vln-114}).
Each episode allows up to 2,000 steps.
We report Success Rate (SR), Independent Success Rate (ISR), Conditional Success Rate (CSR), and CSR Weighted by Ground Truth (CGT) using the official metric definitions~\cite{song2025lhvln}.
For MultiON~2.0, we evaluate three- and five-goal sequences (3ON and 5ON), each with Cylinder (CYL) and Natural (NAT) objects.
Each setting contains 1,050 episodes, with an official action budget of 2,500 steps per episode~\cite{raychaudhuri2024mopa}.
We use the official metrics: Success measures whether all goals are completed, while Progress measures the fraction of goals reached~\cite{raychaudhuri2024mopa}.
Success Weighted by Path Length (SPL) and Progress Weighted by Path Length (PPL) further account for path efficiency~\cite{anderson2018evaluation,wani2020multion}.
We follow the task protocol in Sec.~\ref{sec:method-overview}, using a 1\,m distance threshold for subgoal success on both benchmarks.

\paragraph{Baselines.}
We compare \textit{NavInOne} with three groups of state-of-the-art baselines on \textit{LHPR-VLN-114}.
\textbf{End-to-end} baselines include the pretrained and finetuned variants of NaviLLM~\cite{zheng2024towards}.
\textbf{Reasoning-based} baselines include GLM-4v prompt~\cite{glm2024chatglm,song2025lhvln}, GPT-4 + NaviLLM~\cite{song2025lhvln}, MGDM~\cite{song2025lhvln}, Aux-Think~\cite{wang2025auxthink}, and FantasyVLN~\cite{zuo2026fantasyvln}.
\textbf{Agentic} baselines include GPT-5.6 Sol~\cite{openai2026gpt56} and Claude Opus 5~\cite{anthropic2026opus5}.
We also include Random as a reference policy.
On MultiON~2.0, we compare with the state-of-the-art modular navigation method MOPA~\cite{raychaudhuri2024mopa}.
We re-evaluate FantasyVLN using its official weights and access the two agentic baselines through APIs.
We use the official implementation of MOPA.
All methods use the same evaluation protocol on each benchmark.

\paragraph{Implementation Details.}
We initialize \textit{NavInOne} from SenseNova-SI~1.4~\cite{cai2026sensenovasi}, which uses InternVL3-8B~\cite{zhu2025internvl3} as its backbone.
We freeze the visual encoder and train the language model and multimodal projection.
The main configuration uses AdamW~\cite{loshchilov2019adamw} with a learning rate of $5\times10^{-6}$, weight decay of 0.05, a cosine schedule, and 3\% warmup.
We train for one epoch on 64 H800 80GB GPUs with a global batch size of 2,048, 448-pixel images, and a maximum sequence length of 16,384.
LHPR-VLN and MultiON receive equal effective sampling weight.
The main training mixture contains 13.03M effective QA samples per epoch after repeated sampling.
Within each task source, navigation, subtask decomposition, semantic region identification, target visibility judgment, and same-region judgment account for 49.94\%, 3.94\%, 15.86\%, 21.01\%, and 9.25\% of the effective samples, respectively.

\setcounter{topnumber}{1}
\begin{figure*}[!t]
    \centering
    \includegraphics[width=0.86\textwidth]{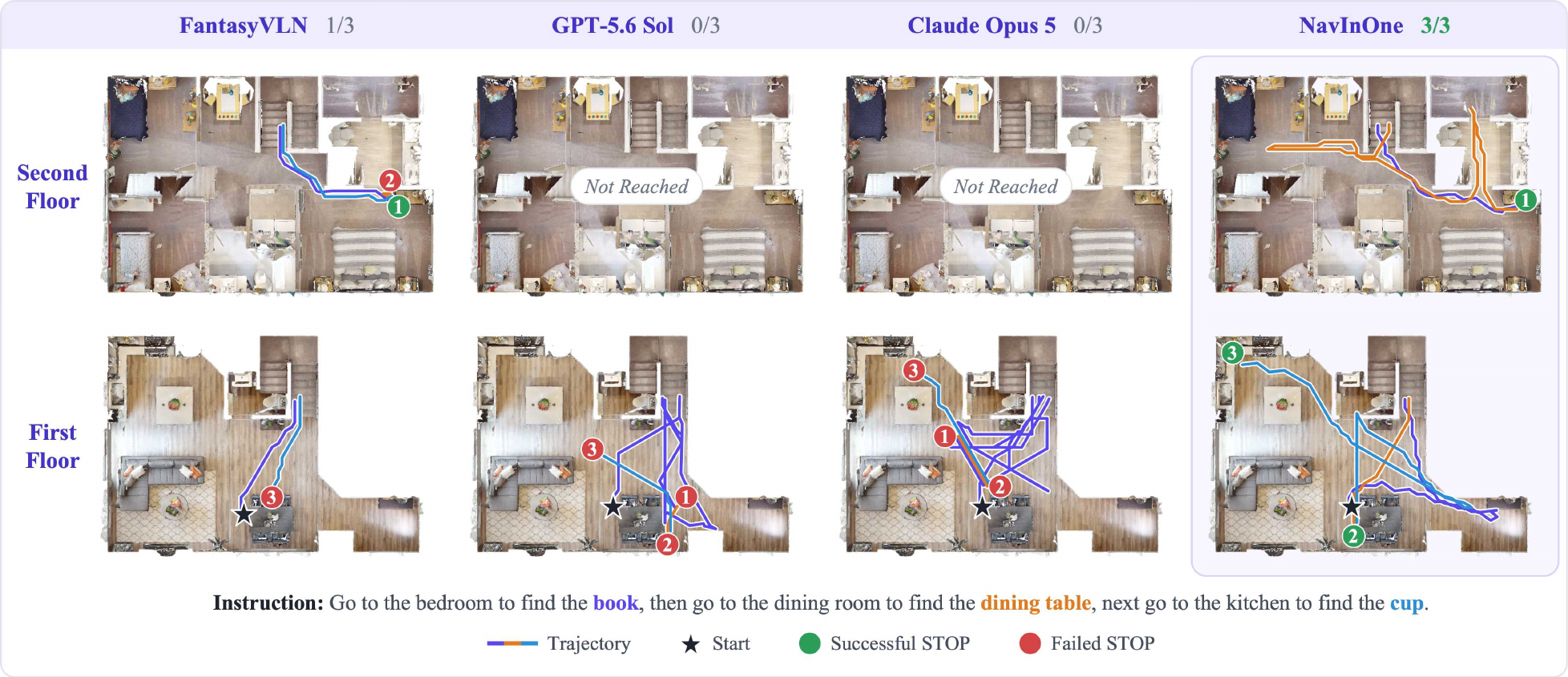}
    \caption{\textbf{Top-down navigation trajectories} for a three-goal episode across two floors.}
    \label{fig:topdown-trajectories}
\end{figure*}

\begin{table}[t]
    \centering
    \captionsetup{skip=4pt,singlelinecheck=false}
    \caption{Navigation performance on \textit{LHPR-VLN-114} across different methods.}
    \label{tab:lhpr-main}
    \small
    \renewcommand{\arraystretch}{1.00}
    \setlength{\tabcolsep}{3pt}
    \begin{tabular*}{\linewidth}{@{\extracolsep{\fill}}lrrrr@{}}
        \toprule
        \textbf{Method} & \multicolumn{1}{c}{\textbf{SR}} & \multicolumn{1}{c}{\textbf{ISR}} & \multicolumn{1}{c}{\textbf{CSR}} & \multicolumn{1}{c}{\textbf{CGT}} \\
        \midrule
        \multicolumn{5}{@{}l}{\textit{End-to-end}} \\
        Random                & 0.00 & 0.00  & 0.00  & 0.00  \\
        NaviLLM (Pretrain)~\cite{zheng2024towards}    & 0.00 & 0.00  & 0.00  & 0.00  \\
        NaviLLM (Finetuned)~\cite{zheng2024towards}   & 0.00 & 2.72  & 1.97  & 1.65  \\
        \midrule
        \multicolumn{5}{@{}l}{\textit{Reasoning-based}} \\
        GLM-4v prompt~\cite{glm2024chatglm,song2025lhvln}         & 0.00 & 0.00  & 0.00  & 0.00  \\
        GPT-4 + NaviLLM~\cite{song2025lhvln}       & 0.00 & 2.38  & 1.61  & 1.29  \\
        MGDM~\cite{song2025lhvln}                  & 0.00 & 1.36  & 1.27  & 0.91  \\
        Aux-Think~\cite{wang2025auxthink}             & 0.00 & 3.74  & 1.78  & 1.51  \\
        FantasyVLN~\cite{zuo2026fantasyvln}            & 0.88 & 14.29 & 12.32 & 11.98 \\
        \midrule
        \multicolumn{5}{@{}l}{\textit{Agentic}} \\
        GPT-5.6 Sol~\cite{openai2026gpt56}        & 2.63 & 14.29 & 10.58 & 9.68  \\
        Claude Opus 5~\cite{anthropic2026opus5}    & 5.26 & 26.87 & 17.82 & 17.84 \\
        \addlinespace[2pt]
        \textbf{\textit{NavInOne}} & \textbf{11.40} & \textbf{31.63} & \textbf{25.77} & \textbf{27.20} \\
        \bottomrule
    \end{tabular*}
\end{table}

\begin{table}[t]
    \centering
    \captionsetup{skip=4pt,singlelinecheck=false}
    \caption{Navigation performance on the MultiON 2.0 validation split~\cite{raychaudhuri2024mopa} across different methods. CYL and NAT denote Cylinder and Natural objects.}
    \label{tab:multion-main}
    \small
    \renewcommand{\arraystretch}{1.00}
    \setlength{\tabcolsep}{3pt}
    \begin{tabular*}{\linewidth}{@{\extracolsep{\fill}}lcrrrr@{}}
        \toprule
        \textbf{Method} & \textbf{Objects} & \multicolumn{1}{c}{\textbf{Success}} & \multicolumn{1}{c}{\textbf{Progress}} & \multicolumn{1}{c}{\textbf{SPL}} & \multicolumn{1}{c}{\textbf{PPL}} \\
        \midrule
        \multicolumn{6}{@{}l}{\textit{3-Object Navigation}} \\
        MOPA & CYL & 32.95 & \multicolumn{1}{c}{55.40} & \multicolumn{1}{c}{13.64} & \multicolumn{1}{c}{20.45} \\
        MOPA & NAT & 28.76 & \multicolumn{1}{c}{58.57} & \multicolumn{1}{c}{11.93} & \multicolumn{1}{c}{19.95} \\
        \addlinespace[2pt]
        \textbf{\textit{NavInOne}} & CYL & \textbf{41.33} & \multicolumn{1}{c}{54.03} & \multicolumn{1}{c}{12.00} & \multicolumn{1}{c}{17.39} \\
        \textbf{\textit{NavInOne}} & NAT & \textbf{39.24} & \multicolumn{1}{c}{53.68} & \multicolumn{1}{c}{11.54} & \multicolumn{1}{c}{17.49} \\
        \midrule
        \multicolumn{6}{@{}l}{\textit{5-Object Navigation}} \\
        MOPA & CYL & 13.33 & \multicolumn{1}{c}{43.05} & \multicolumn{1}{c}{5.94} & \multicolumn{1}{c}{16.40} \\
        MOPA & NAT & 14.95 & \multicolumn{1}{c}{53.24} & \multicolumn{1}{c}{6.90} & \multicolumn{1}{c}{18.94} \\
        \addlinespace[2pt]
        \textbf{\textit{NavInOne}} & CYL & \textbf{25.90} & \multicolumn{1}{c}{44.32} & \multicolumn{1}{c}{6.91} & \multicolumn{1}{c}{12.46} \\
        \textbf{\textit{NavInOne}} & NAT & \textbf{22.76} & \multicolumn{1}{c}{42.76} & \multicolumn{1}{c}{6.09} & \multicolumn{1}{c}{12.08} \\
        \bottomrule
    \end{tabular*}
\end{table}

\subsection{Main Results}

\paragraph{\textit{LHPR-VLN-114}.}
The qualitative results in Fig.~\ref{fig:topdown-trajectories} suggest that \textit{NavInOne} explores environments and completes long-horizon, multi-stage tasks more effectively than the baselines.
Table~\ref{tab:lhpr-main} shows that \textit{NavInOne} outperforms all compared methods across SR, ISR, CSR, and CGT.
The end-to-end baselines record 0.00\% SR, while FantasyVLN leads the reasoning-based methods with 14.29\% ISR but only 0.88\% SR.
Completing an entire goal sequence remains difficult even when individual targets can be reached.
The agentic baselines achieve higher SR, reaching 2.63\% for GPT-5.6 Sol and 5.26\% for Claude Opus 5.
\textit{NavInOne} raises SR to 11.40\%, a gain of 6.14 percentage points over the strongest baseline Claude Opus 5.
It also improves ISR from 26.87\% to 31.63\% and achieves higher CSR and CGT.
The gains in subgoal performance and full-sequence completion demonstrate the effectiveness of \textit{NavInOne} as an all-in-one model for sequential multi-object navigation.

\paragraph{MultiON 2.0.}
As shown in Table~\ref{tab:multion-main}, \textit{NavInOne} improves Success over MOPA by 7.81--12.57 percentage points across all four settings.
Success is lower on 5ON than on 3ON for both methods, although \textit{NavInOne} remains ahead for both cylinder and natural objects.
The largest gain is on 5ON-CYL, where Success increases from 13.33\% to 25.90\%.
On 5ON-NAT, Success increases from 14.95\% to 22.76\%, while Progress decreases from 53.24\% to 42.76\%.
In this setting, \textit{NavInOne} completes all goals in more episodes but reaches a smaller fraction of goals on average.
Across the four settings, Progress and SPL improve only on 5ON-CYL, and PPL is consistently lower than MOPA's.

\subsection{Capability Ablations and Analysis}
\label{sec:joint-capability-analysis}

\textit{NavInOne} improves sequential multi-object navigation performance on \textit{LHPR-VLN-114} and MultiON~2.0.
We now examine how joint training helps its interdependent sub-capabilities work together.

\paragraph{Sub-Capability Ablation.}
We first ablate subgoal decomposition, spatial understanding, and visual stop verification individually to assess their contributions to navigation.
For each ablation, we retrain the model without the capability's supervision and disable its inference functions while retaining action prediction.
All variants follow the task protocol in Sec.~\ref{sec:method-overview}; without visual stop verification, the model's proposed $\mathtt{STOP}$ is executed directly.
In Table~\ref{tab:capability-ablation}, removing subgoal decomposition reduces SR to 0.00\% despite an ISR of 14.97\%.
The agent still completes individual subgoals but no full sequence.
Removing spatial understanding lowers SR to 4.39\% and reduces ISR, CSR, and CGT.
Without visual stop verification, ISR remains close to the complete model at 30.27\% versus 31.63\%, but SR drops from 11.40\% to 7.89\%.
All three sub-capabilities contribute to full-sequence navigation.

\begin{table}[!htbp]
    \centering
    \caption{Sub-capability ablations on \textit{LHPR-VLN-114}. \mbox{Decomp.}, Spatial, and \mbox{Verif.} denote Subgoal Decomposition, Spatial Understanding, and Visual Stop Verification. Each ablation removes the corresponding supervision and inference functions; ablating spatial understanding also disables spatial memory.}
    \label{tab:capability-ablation}
    \small
    \setlength{\tabcolsep}{3pt}
    \begin{tabular*}{\linewidth}{@{\extracolsep{\fill}}cccrrrr@{}}
        \toprule
        Decomp. & Spatial & Verif. & SR & ISR & CSR & CGT \\
        \midrule
        \ding{55} & \ding{51} & \ding{51} & 0.00 & 14.97 & 11.14 & 12.88 \\
        \ding{51} & \ding{55} & \ding{51} & 4.39 & 22.45 & 16.11 & 16.06 \\
        \ding{51} & \ding{51} & \ding{55} & 7.89 & 30.27 & 21.78 & 21.44 \\
        \ding{51} & \ding{51} & \ding{51} & \textbf{11.40} & \textbf{31.63} & \textbf{25.77} & \textbf{27.20} \\
        \bottomrule
    \end{tabular*}
\end{table}

\paragraph{Synergy Analysis.}
We compare \textit{NavInOne} with a modular variant to assess coordination under joint training.
The modular variant uses four independently trained models for action prediction, subgoal decomposition, spatial understanding, and visual stop verification.
The spatial understanding model handles both semantic region identification and region-instance association.
\textit{NavInOne} jointly learns these capabilities in a shared model.
Both variants use the same initialization, training data, training budget, and execution harness.
Table~\ref{tab:modular-unified} shows that the shared model increases SR from 4.39\% to 11.40\%, reaching 2.6$\times$ the modular variant's success rate.
ISR also increases from 28.91\% to 31.63\%.
The gains in subgoal performance and full-sequence completion suggest that joint training improves coordination among sub-capabilities.

\begin{table}[!htbp]
    \centering
    \caption{Navigation performance on \textit{LHPR-VLN-114} with four independent sub-capability models and a shared model under the same execution harness.}
    \label{tab:modular-unified}
    \small
    \begin{tabular*}{\linewidth}{@{\extracolsep{\fill}}lrrrr@{}}
        \toprule
        Variant & SR & ISR & CSR & CGT \\
        \midrule
        Modular & 4.39 & 28.91 & 21.28 & 24.04 \\
        \textit{NavInOne} & \textbf{11.40} & \textbf{31.63} & \textbf{25.77} & \textbf{27.20} \\
        \bottomrule
    \end{tabular*}
\end{table}

\paragraph{Mutual Enhancement Analysis.}
To test whether sub-capabilities benefit from one another, we train subgoal decomposition, spatial understanding, and visual stop verification separately and in different combinations.
Action prediction is excluded, and \emph{All} combines these three sub-capabilities.
A VLM assesses prediction correctness on all evaluation examples generated from the episodes in \textit{LHPR-VLN-114}.
In Table~\ref{tab:joint-training}, jointly training spatial understanding and visual stop verification improves their respective accuracies from 78.28\% to 78.79\% and from 87.77\% to 87.93\%.
Training all three together raises these accuracies to 79.39\% and 89.24\%, improving on separate training by 1.11 and 1.47 percentage points.
Subgoal decomposition reaches 100\% accuracy in every relevant training combination, suggesting that the task is relatively simple in this evaluation setting.
Joint training can therefore improve individual sub-capabilities through complementary supervision.

\begin{table}[!htbp]
    \centering
    \captionsetup{skip=4pt,singlelinecheck=false}
    \caption{Accuracy of individual sub-capabilities under separate and joint training on \textit{LHPR-VLN-114}. \mbox{Decomp.}, Spatial, and \mbox{Verif.} denote Subgoal Decomposition, Spatial Understanding, and Visual Stop Verification. All includes these three sub-capabilities and excludes action prediction.}
    \label{tab:joint-training}
    \small
    \renewcommand{\arraystretch}{1.10}
    \setlength{\tabcolsep}{2pt}
    \begin{tabular*}{\linewidth}{@{\extracolsep{\fill}}lrrr@{}}
        \toprule
        \multirow{2}{*}[-0.5ex]{\textbf{Training}} & \multicolumn{3}{c}{\textbf{Accuracy (\%)}} \\
        \cmidrule(lr){2-4}
        & \multicolumn{1}{c}{\textbf{Decomp.}} & \multicolumn{1}{c}{\textbf{Spatial}} & \multicolumn{1}{c}{\textbf{Verif.}} \\
        \midrule
        Decomp.         & 100.00 & \multicolumn{1}{c}{\textemdash} & \multicolumn{1}{c}{\textemdash} \\
        Spatial         & \multicolumn{1}{c}{\textemdash} & 78.28 & \multicolumn{1}{c}{\textemdash} \\
        Verif.          & \multicolumn{1}{c}{\textemdash} & \multicolumn{1}{c}{\textemdash} & 87.77 \\
        \midrule
        Decomp. + Spatial & 100.00 & 79.30 & \multicolumn{1}{c}{\textemdash} \\
        Decomp. + Verif. & 100.00 & \multicolumn{1}{c}{\textemdash} & 88.55 \\
        Spatial + Verif. & \multicolumn{1}{c}{\textemdash} & 78.79 & 87.93 \\
        \midrule
        \textbf{All} & \textbf{100.00} & \textbf{79.39} & \textbf{89.24} \\
        \bottomrule
    \end{tabular*}
\end{table}

In summary, joint training in an all-in-one model strengthens individual sub-capabilities and improves their coordination, enabling more reliable sequential multi-object navigation.

\begin{table}[!b]
    \centering
    \caption{Navigation performance on \textit{LHPR-VLN-114} with shortest-path and DFS training trajectories.}
    \label{tab:trajectory-construction}
    \small
    \setlength{\tabcolsep}{3pt}
    \begin{tabular*}{\linewidth}{@{\extracolsep{\fill}}lrrrr@{}}
        \toprule
        Trajectory & SR & ISR & CSR & CGT \\
        \midrule
        Shortest Path & 1.75 & 6.12 & 5.66 & 4.06 \\
        DFS & \textbf{3.51} & \textbf{10.20} & \textbf{9.65} & \textbf{8.63} \\
        \bottomrule
    \end{tabular*}
\end{table}

\begin{figure*}[!t]
    \centering
    \includegraphics[width=\textwidth]{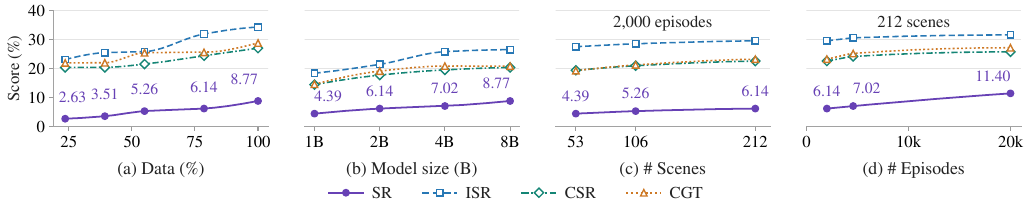}
    \caption{Scaling analyses on \textit{LHPR-VLN-114}. (a) Training-data fraction. (b) Model size. (c) Training scenes with 2,000 episodes. (d) Training episodes with 212 scenes. Markers show evaluated settings, with shape-preserving interpolating curves.}
    \label{fig:scaling-analysis}
\end{figure*}

\subsection{Effect of Exploratory Supervision}
\label{sec:exploratory-supervision}

We assess whether exploratory supervision improves sequential multi-object navigation.
We fine-tune SenseNova-SI~1.4 on shortest-path or DFS trajectories constructed from the same official LHPR-VLN training episodes.
All settings other than the training trajectories are identical.
Table~\ref{tab:trajectory-construction} shows that DFS raises SR from 1.75\% to 3.51\% and ISR from 6.12\% to 10.20\%, with gains in CSR and CGT as well.
DFS trajectories provide more effective navigation supervision than shortest-path trajectories.

\subsection{Data and Model Scaling}
\label{sec:data-model-scaling}

We examine whether navigation performance improves with more training data and larger models.
We vary the data fraction for SenseNova-SI~1.4 and model size within InternVL3.5, using only LHPR-VLN training data from \textit{NavInOne-Spatial} and three training epochs in both studies.
As shown in Fig.~\ref{fig:scaling-analysis}(a), increasing the fraction of the QA pool from 23.58\% to 100\% raises SR from 2.63\% to 8.77\%.
Increasing model size from 1B to 8B raises SR from 4.39\% to 8.77\%, as shown in Fig.~\ref{fig:scaling-analysis}(b).
These results indicate scaling behavior within the evaluated data and model sizes.

We further examine how increasing the numbers of training scenes and episodes separately affects performance.
We vary scene count with 2,000 episodes and episode count with 212 scenes, keeping the other settings of the main experiment unchanged.
Fig.~\ref{fig:scaling-analysis}(c,d) shows that increasing scenes from 53 to 212 raises SR from 4.39\% to 6.14\%, while increasing episodes from 2,000 to 19,977 raises SR from 6.14\% to 11.40\%.
Increasing either count improves all four navigation metrics.

\subsection{Inference Efficiency}

We assess whether \textit{NavInOne} reduces navigation runtime relative to the two agentic baselines.
All methods use the same \textit{LHPR-VLN-114} episodes, a budget of 2,000 steps per episode, and a maximum action chunk of five steps.
\textit{NavInOne} runs on a single NVIDIA H800 GPU, while GPT-5.6 Sol and Claude Opus 5 are accessed through APIs.
Table~\ref{tab:inference-efficiency} shows that \textit{NavInOne} makes more model calls per episode but has lower average call latency and cumulative model-call time.
Its wall-clock time of 29.20\,min per episode corresponds to 2.76$\times$ and 2.67$\times$ speedups over the two baselines, respectively.
These results show that \textit{NavInOne} achieves efficient inference on a single GPU.

\begin{table}[H]
    \centering
    \caption{Inference efficiency on \textit{LHPR-VLN-114} under the evaluated local and API deployments. ACL: Average Model-Call Latency (s/call); NC: Number of Model Calls (calls/episode); CMT: Cumulative Model-Call Time (min/episode); WCT: Wall-Clock Time (min/episode). All values are means.}
    \label{tab:inference-efficiency}
    \footnotesize
    \renewcommand{\arraystretch}{1.12}
    \setlength{\tabcolsep}{3pt}
    \begin{tabular*}{\linewidth}{@{\extracolsep{\fill}}lrrrr@{}}
        \toprule
        \textbf{Method} & \multicolumn{1}{c}{\textbf{ACL}} & \multicolumn{1}{c}{\textbf{NC}} & \multicolumn{1}{c}{\textbf{CMT}} & \multicolumn{1}{c}{\textbf{WCT}} \\
        \midrule
        GPT-5.6 Sol~\cite{openai2026gpt56}  & 51.510 & 85.22 & 73.16 & 80.47 \\
        Claude Opus 5~\cite{anthropic2026opus5} & 30.387 & 153.56 & 77.77 & 77.84 \\
        \addlinespace[2pt]
        \textbf{\textit{NavInOne}} & \textbf{1.142} & 632.67 & \textbf{12.04} & \textbf{29.20} \\
        \bottomrule
    \end{tabular*}
\end{table}

\subsection{Real-World Navigation}
\label{sec:real-world-main}

\begin{figure}[H]
    \centering
    \includegraphics[width=\linewidth]{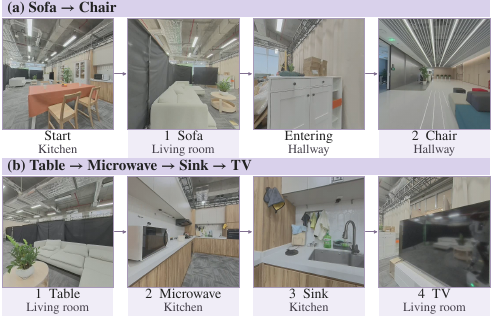}
    \caption{Two selected successful real-world rollouts. Numbered labels indicate goal order. Intermediate observations are omitted.}
    \label{fig:real-world-main}
\end{figure}

We directly deploy the model from our main experiments on a Galbot G1 robot for tasks modeled on LHPR-VLN.
The examples in Fig.~\ref{fig:real-world-main} suggest that \textit{NavInOne} can generalize to real-world multi-object navigation.
Experimental details and all results are provided in Appendix~\ref{sec:real-world-navigation}.

\setcounter{topnumber}{99}

\section{Conclusion}

\textit{NavInOne} shows that jointly learning interdependent agentic capabilities in a single model improves success across sequential navigation goals.
These results suggest that shared representations help the capabilities reinforce one another during learning and coordinate more effectively during navigation.
We hope this perspective will guide embodied agent design for longer and more varied tasks.

\clearpage
\section*{LLM Usage Statement}
We used OpenAI Codex with GPT-6 Astra and GPT-6.1 Sol throughout manuscript preparation and code development, including drafting and revising text, language editing, and figure preparation. Claude Code with Claude Opus~5.5 was also used to assist with figure preparation.

For the construction of \textit{LHPR-VLN-114}, GPT-5.5 was used to screen target visibility at ground-truth subgoal endpoints. Episodes flagged as potentially containing a non-visible target were manually inspected, and exclusions were made only after human confirmation. GPT-5.6 Sol and Claude Opus 5 were used as navigation baselines, as described in Sec.~4.

We take full responsibility for the content of this paper, including its text, figures, code, experimental results, and conclusions.

{
    \small
    \bibliographystyle{ieeenat_fullname}
    \bibliography{main}
}

\clearpage
\appendix
\onecolumn
\setlength{\intextsep}{6pt plus 2pt minus 2pt}
\section{Construction of \textit{LHPR-VLN-114}}
\label{sec:lhpr-vln-114}

\begin{figure}[!htbp]
    \centering
    \includegraphics[width=0.82\textwidth]{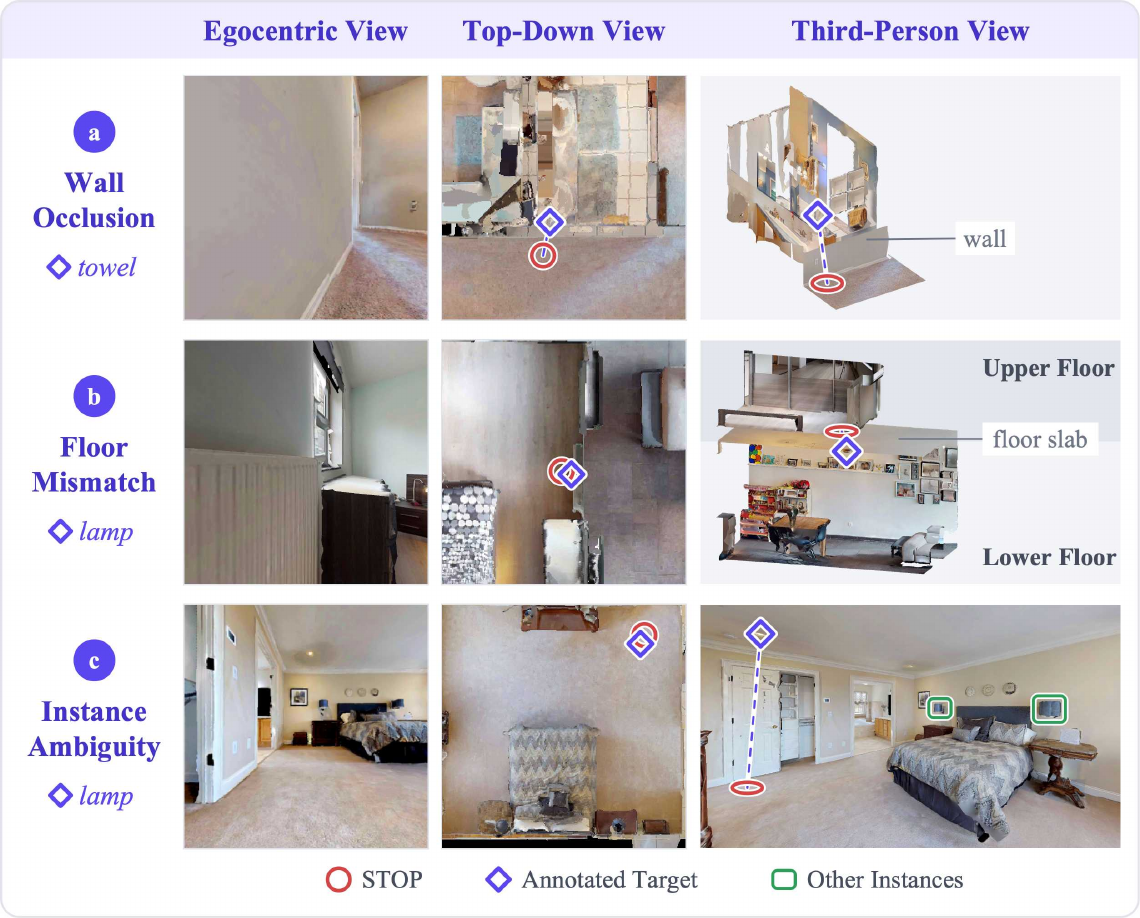}
    \caption{\textbf{Examples excluded from \textit{LHPR-VLN-114}.} Egocentric, top-down, and third-person views illustrate (a) a towel occluded by a wall, (b) a lamp separated from the endpoint by a floor slab, and (c) an annotated lamp that is not visible although other lamps are visible. Red circles mark reference stopping locations, purple diamonds mark annotated targets, and green boxes mark other instances of the same category.}
    \label{fig:filtered-episodes}
\end{figure}

An agent must judge completion from its observations, yet a ground-truth endpoint does not always reveal the annotated target.
Habitat-Sim maps an object's 3D position to a navigable snap point by selecting the nearest point on the navigation mesh, without checking target visibility.
This can place the endpoint across a wall or on another floor, as shown in Fig.~\ref{fig:filtered-episodes}.
The action space also lacks a look-up action, so objects directly overhead may remain outside the agent's view at the endpoint.

We therefore screen the full LHPR-VLN test split using GPT-5.5 to check target visibility in the observations at each ground-truth subgoal endpoint.
We then manually inspect episodes flagged as containing a non-visible target.
We exclude an episode only if this review confirms that at least one annotated target instance is not visible at its corresponding endpoint.
Seeing another object of the same category does not establish visibility of the annotated instance.
The remaining 114 episodes form \textit{LHPR-VLN-114}.

\clearpage
\section{Results on the Full LHPR-VLN Test Split}
\label{sec:lhpr-full-results}

Table~\ref{tab:lhpr-full} reports results on all 205 episodes of the original LHPR-VLN test split.
\textit{NavInOne} achieves 7.80\% SR and 28.07\% ISR, outperforming the baselines with reported results on all four metrics.

\begin{table}[!htbp]
    \centering
    \captionsetup{skip=4pt,singlelinecheck=false}
    \caption{Navigation performance on the full LHPR-VLN test split (205 episodes). \textemdash{} denotes results not reported.}
    \label{tab:lhpr-full}
    \small
    \renewcommand{\arraystretch}{1.00}
    \setlength{\tabcolsep}{3pt}
    \begin{tabular*}{0.82\linewidth}{@{\extracolsep{\fill}}lrrrr@{}}
        \toprule
        \textbf{Method} & \multicolumn{1}{c}{\textbf{SR}} & \multicolumn{1}{c}{\textbf{ISR}} & \multicolumn{1}{c}{\textbf{CSR}} & \multicolumn{1}{c}{\textbf{CGT}} \\
        \midrule
        \multicolumn{5}{@{}l}{\textit{End-to-end}} \\
        Random & 0.00 & 0.00 & 0.00 & 0.00 \\
        NaviLLM (Pretrain)~\cite{zheng2024towards} & 0.00 & 0.00 & 0.00 & 0.00 \\
        NaviLLM (Finetuned)~\cite{zheng2024towards} & 0.00 & 1.77 & 1.27 & 2.62 \\
        \midrule
        \multicolumn{5}{@{}l}{\textit{Reasoning-based}} \\
        GLM-4v prompt~\cite{glm2024chatglm,song2025lhvln} & 0.00 & 0.00 & 0.00 & 0.00 \\
        GPT-4 + NaviLLM~\cite{song2025lhvln} & 0.00 & 2.19 & 1.46 & 2.62 \\
        MGDM~\cite{song2025lhvln} & 0.00 & 2.35 & 1.65 & 2.92 \\
        Aux-Think~\cite{wang2025auxthink} & 0.65 & 3.16 & 2.04 & 1.47 \\
        FantasyVLN~\cite{zuo2026fantasyvln} & 2.44 & 11.01 & 9.64 & 8.99 \\
        \midrule
        \multicolumn{5}{@{}l}{\textit{Agentic}} \\
        GPT-5.6 Sol~\cite{openai2026gpt56} & \multicolumn{1}{c}{\textemdash} & \multicolumn{1}{c}{\textemdash} & \multicolumn{1}{c}{\textemdash} & \multicolumn{1}{c}{\textemdash} \\
        Claude Opus 5~\cite{anthropic2026opus5} & \multicolumn{1}{c}{\textemdash} & \multicolumn{1}{c}{\textemdash} & \multicolumn{1}{c}{\textemdash} & \multicolumn{1}{c}{\textemdash} \\
        \addlinespace[2pt]
        \textbf{\textit{NavInOne}} & \textbf{7.80} & \textbf{28.07} & \textbf{21.32} & \textbf{21.17} \\
        \bottomrule
    \end{tabular*}%

\end{table}

\section{Ground-Truth Replacement}
\label{sec:gt-replacement}

We test whether Ground Truth (GT) subgoal decomposition and spatial memory improve navigation over the model's own predictions.
Using the model from the main results without retraining, we replace either component or both with GT at inference on \textit{LHPR-VLN-114}, keeping all other settings unchanged.
Table~\ref{tab:gt-replacement} shows that SR drops from 11.40\% to 9.65\%, 4.39\%, and 5.26\% with GT subgoal decomposition, GT spatial memory, and both, respectively.
ISR, CSR, and CGT also decrease in all three variants.
Training uses GT subgoals and spatial memory, whereas inference normally uses model predictions.
The advantage of model predictions over GT replacements suggests that joint learning may help mitigate exposure bias from this mismatch.

\begin{table}[!htbp]
    \centering
    \captionsetup{skip=4pt,singlelinecheck=false}
    \caption{Ground Truth (GT) replacement at inference on \textit{LHPR-VLN-114} using the model from the main results.}
    \label{tab:gt-replacement}
    \small
    \renewcommand{\arraystretch}{1.00}
    \setlength{\tabcolsep}{3pt}
    \begin{tabular*}{0.82\linewidth}{@{\extracolsep{\fill}}lrrrr@{}}
        \toprule
        \textbf{Inference variant} & \multicolumn{1}{c}{\textbf{SR}} & \multicolumn{1}{c}{\textbf{ISR}} & \multicolumn{1}{c}{\textbf{CSR}} & \multicolumn{1}{c}{\textbf{CGT}} \\
        \midrule
        \textbf{\textit{NavInOne}} & \textbf{11.40} & \textbf{31.63} & \textbf{25.77} & \textbf{27.20} \\
        GT subgoal decomposition & 9.65 & 29.59 & 24.58 & 26.80 \\
        GT spatial memory & 4.39 & 27.89 & 20.80 & 23.54 \\
        GT decomposition and memory & 5.26 & 28.91 & 21.32 & 23.88 \\
        \bottomrule
    \end{tabular*}%

\end{table}

\clearpage
\section{Runtime Harness}
\label{sec:runtime-algorithm}

Algorithm~\ref{alg:navinone-harness} details the runtime procedure described in Secs.~\ref{sec:spatial-memory} and~\ref{sec:task-progression}.
The environment terminates after the final subgoal's $\mathtt{STOP}$ or when the action budget is exhausted.

\begin{algorithm}[H]
\caption{\textit{NavInOne} Runtime Harness}
\label{alg:navinone-harness}
\begin{lstlisting}[style=navalgo]
# I, E, pi: instruction, environment, and shared multimodal model
# S: ordered subgoals; M: spatial memory graph
# O: past three-view observations; o_t: current three-view observation

S = subtask_decompose(I, pi)
k = 0
M, O = empty, []
o_t = observe(E)

while k < len(S) and not terminated(E):
    # Update spatial memory at the action-chunk boundary.
    r_t = region_recognize(o_t, front_views(O), pi)
    p_t = capture_panorama(E)
    v_t = match_region(p_t, r_t, M, pi)
    M = update_graph(M, v_t, r_t, p_t)

    # Predict an action chunk using the current subgoal and memory.
    a_t = action_predict(S[k], o_t, front_views(O), text(M), pi)

    for a in a_t:
        if terminated(E):
            break
        if a == STOP:
            recent = (O + [o_t])[-5:]
            if not target_visible(S[k], recent, pi):
                break  # Discard the remaining chunk and replan.

        o_next = execute(E, a)
        O.append(o_t)
        o_t = o_next

        # Advance only after STOP is actually executed.
        if a == STOP:
            k += 1
            break  # Start a new decision for the next subgoal.
\end{lstlisting}
\end{algorithm}

\clearpage
\section{Capability Supervision}
\label{sec:capability-supervision}

\begin{table}[H]
    \centering
    \begingroup
    \fontsize{9}{10.5}\selectfont
    \definecolor{qaheader}{HTML}{D9D1EB}
    \definecolor{qaanswerfill}{HTML}{F0EDF7}
    \definecolor{qaborder}{HTML}{A89AB8}
    \setlength{\fboxsep}{4pt}
    \setlength{\fboxrule}{0.4pt}
    \setlength{\tabcolsep}{2pt}
    \newcommand{\qaanswer}[1]{%
        \par\vspace{3pt}\noindent
        \fcolorbox{qaborder}{qaanswerfill}{%
            \parbox{\dimexpr\linewidth-2\fboxsep-2\fboxrule\relax}{\raggedright #1}}}
    \newcommand{\qatoken}[1]{\texttt{\textless|#1|\textgreater}}
    \newcommand{\qaviews}[1]{%
        \par\vspace{3pt}\noindent
        \begin{tabular}{@{}ccc@{}}
            \includegraphics[width=40pt]{figures/capability_examples/#1_left.jpg} &
            \includegraphics[width=40pt]{figures/capability_examples/#1_front.jpg} &
            \includegraphics[width=40pt]{figures/capability_examples/#1_right.jpg} \\[-1pt]
            {\scriptsize Left} & {\scriptsize Front} & {\scriptsize Right}
        \end{tabular}\par}
    \newcommand{\qacard}[4]{%
        \noindent\fcolorbox{qaborder}{white}{%
            \begin{minipage}{\dimexpr\linewidth-2\fboxsep-2\fboxrule\relax}
                {\setlength{\fboxsep}{0pt}%
                \colorbox{qaheader}{\parbox{\linewidth}{%
                    \hspace{3pt}\rule[-2.5pt]{0pt}{13pt}\textbf{#1}\hfill{\footnotesize\itshape #2}\hspace{3pt}}}}\par\vspace{2pt}
                \begin{minipage}[t]{0.61\linewidth}
                    \vspace{0pt}\raggedright #3
                \end{minipage}\hfill
                \begin{minipage}[t]{0.35\linewidth}
                    \vspace{0pt}\raggedright\textbf{Supervised answer}\par #4
                \end{minipage}
            \end{minipage}}\par\vspace{3pt}}

    \qacard{Action prediction}{Explore, approach targets, and propose stops}{%
        \textbf{Input:} Current subgoal, three-view RGB observations, historical front views, and textual spatial memory.
        \qaviews{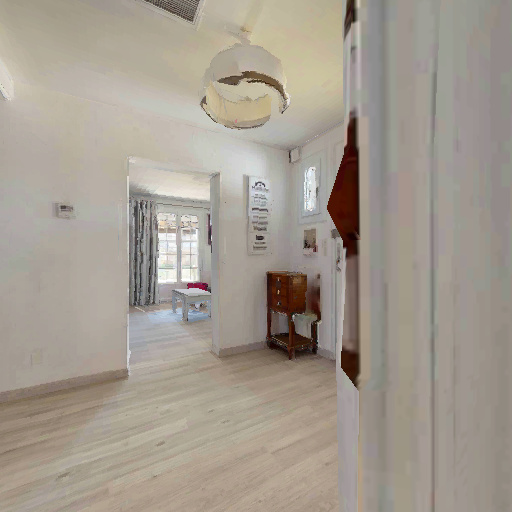}
        \textit{Subgoal:} go to the kitchen to find the coffee machine\par
        \textit{Memory:} [1] hallway; neighbors [0] office, [2] office.
    }{%
        A sequence of at most five actions.
        \qaanswer{\qatoken{forward}\ \qatoken{forward}\par
                  \qatoken{forward}\ \qatoken{forward}\par
                  \qatoken{left}}
    }

    \qacard{Subgoal decomposition}{Initialize the ordered goal sequence}{%
        \textbf{Input:} Complete multi-goal instruction.\par\vspace{4pt}
        \textit{Instruction:} go to the office to find the bag, chair, and laptop
    }{%
        Ordered atomic navigation subgoals.
        \qaanswer{go to the office to find the bag, go to the office to find the chair, go to the office to find the laptop}
    }

    \qacard{Semantic region identification}{Identify the current region category}{%
        \textbf{Input:} Current three-view RGB observations and recent historical front views.
        \qaviews{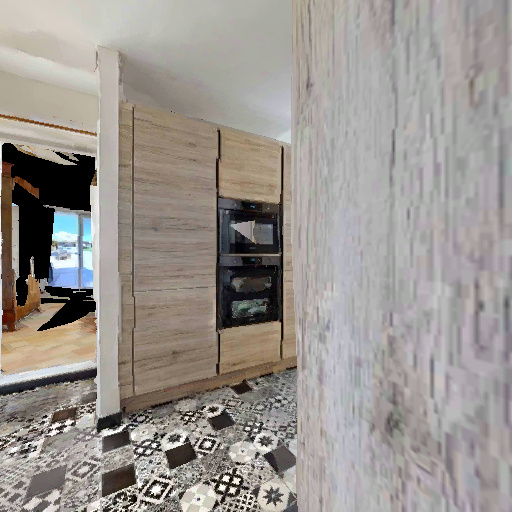}
        \textit{Question:} What is the current semantic region?
    }{%
        The current region's semantic category.
        \qaanswer{\texttt{kitchen}}
    }

    \qacard{Same-region judgment}{Associate observations with region instances}{%
        \textbf{Input:} Two panoramas, each with 12 views at $30^\circ$ intervals.\par\vspace{3pt}
        \begin{tabular}{@{}lcccc@{}}
            & {\scriptsize $0^\circ$} & {\scriptsize $90^\circ$} & {\scriptsize $180^\circ$} & {\scriptsize $270^\circ$} \\
            A & \includegraphics[width=30pt]{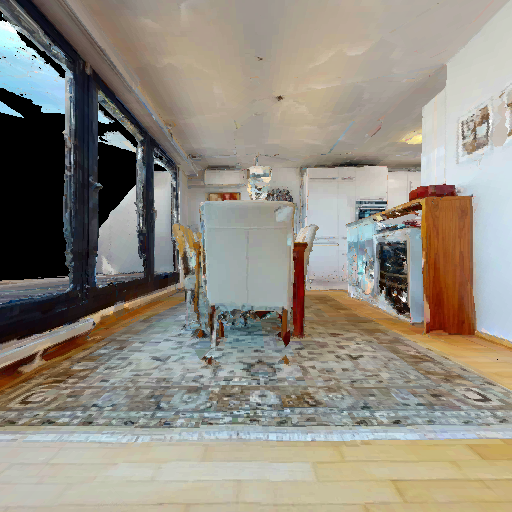} &
                \includegraphics[width=30pt]{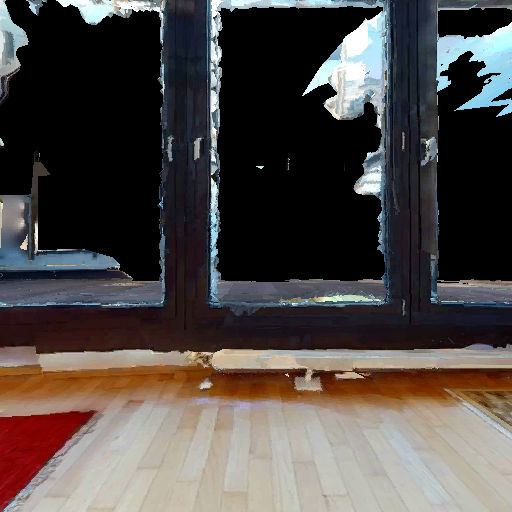} &
                \includegraphics[width=30pt]{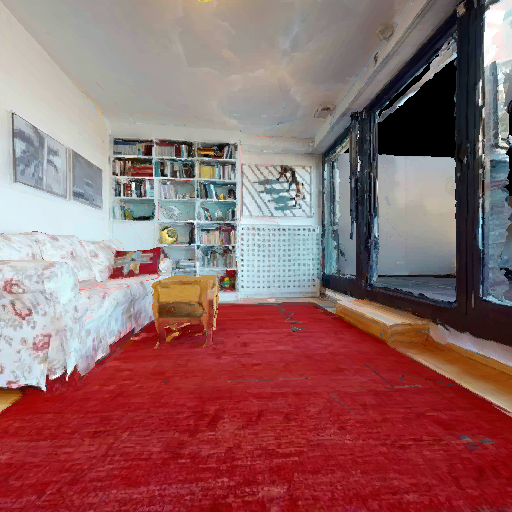} &
                \includegraphics[width=30pt]{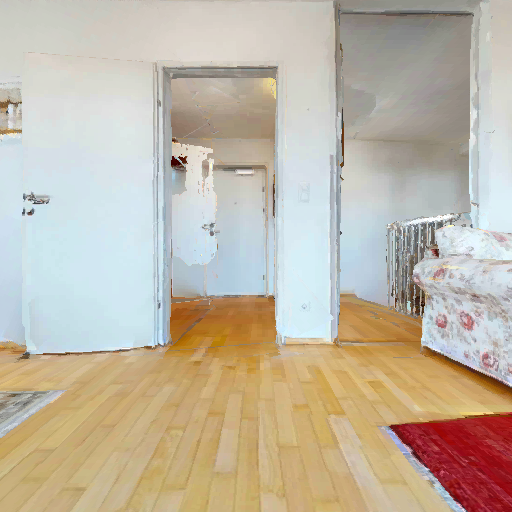} \\
            B & \includegraphics[width=30pt]{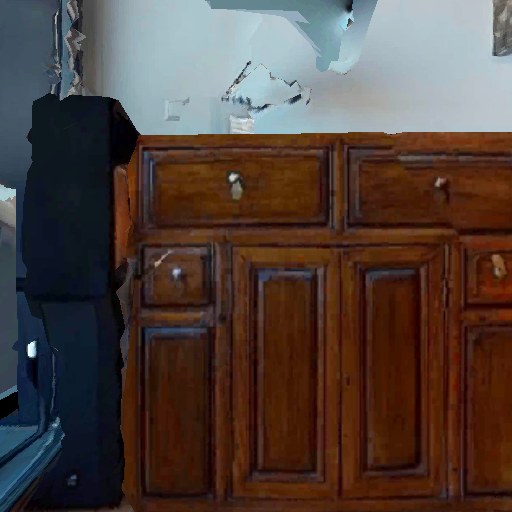} &
                \includegraphics[width=30pt]{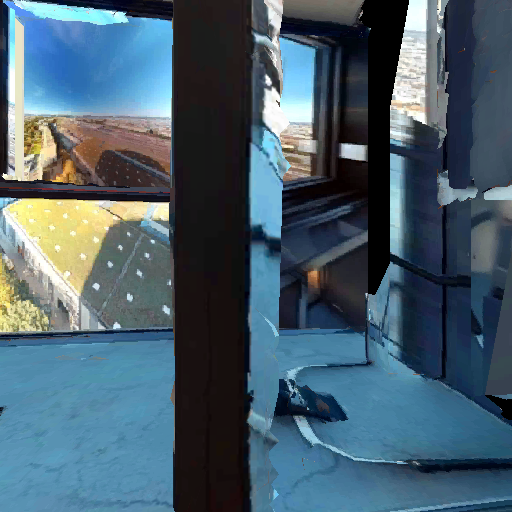} &
                \includegraphics[width=30pt]{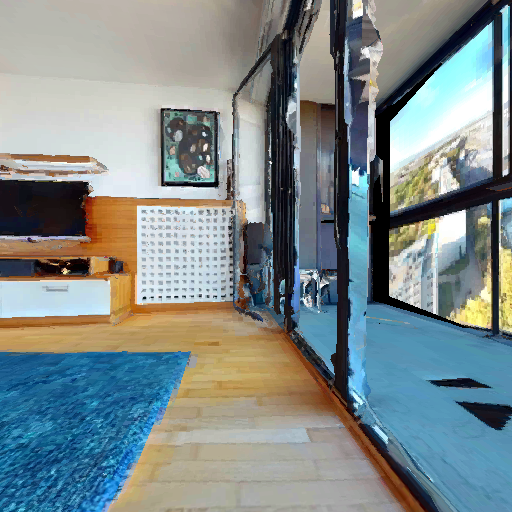} &
                \includegraphics[width=30pt]{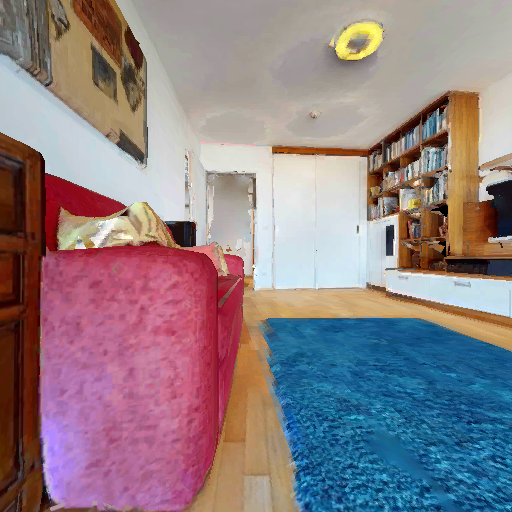}
        \end{tabular}
    }{%
        Whether both panoramas show the same region instance.
        \qaanswer{\texttt{no}}\par\vspace{3pt}
        Two distinct living room instances.
    }

    \qacard{Target visibility judgment}{Visually check proposed stops}{%
        \textbf{Input:} Current subgoal and up to five consecutive three-view observations.\par
        \textit{Subgoal:} go to the kitchen to find the sink
        \qaviews{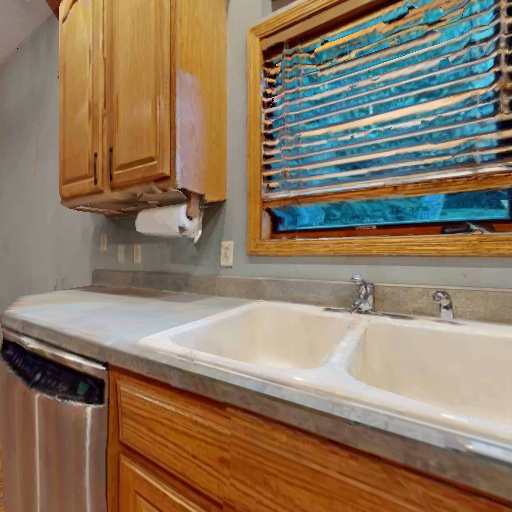}
        {\footnotesize Latest timestep of the five-step window shown.}
    }{%
        Target object name and a yes/no visibility judgment.
        \qaanswer{\texttt{sink, yes}}\par\vspace{3pt}
        Temporal weak supervision.
    }
    \endgroup
    \caption{Five capabilities jointly learned by the same multimodal model, with training examples from \textit{NavInOne-Spatial}. Each box gives the input, supervised answer, and use during navigation. Prompts and memory are abbreviated, action delimiters are omitted, and only selected observations are shown. Target visibility uses temporal weak labels, as described in Sec.~\ref{sec:data-construction}.}
    \label{tab:capability-supervision}
\end{table}
\clearpage

\section{Filtered LHPR-VLN Episodes}
\label{sec:filtered-lhpr-episodes}

Table~\ref{tab:filtered-lhpr-episodes} lists the 473 filtered official LHPR-VLN episodes by split and batch, leaving 579 of the original 1,052 episodes.
Splits follow the numeric scene ID $s$: $s<700$ for train, $700\leq s<800$ for validation, and $s\geq800$ for test.
The batch and episode IDs retain their original numbering before filtering and renumbering.

\begin{table}[H]
    \centering
    \captionsetup{skip=4pt,singlelinecheck=false}
    \caption{Original IDs of filtered LHPR-VLN episodes, grouped by split and batch. The \texttt{episode\_} prefix is omitted from the listed identifiers.}
    \label{tab:filtered-lhpr-episodes}
    \fontsize{9}{10.5}\selectfont
    \renewcommand{\arraystretch}{1.00}
    \setlength{\tabcolsep}{4pt}
    \begin{tabular*}{\linewidth}{@{\extracolsep{\fill}}lrp{0.79\linewidth}@{}}
        \toprule
        \textbf{Batch} & \textbf{Count} & \textbf{Episode IDs} \\
        \midrule
        \multicolumn{3}{@{}l}{\textbf{Train: 345 episodes}} \\
        \addlinespace[1pt]
        \texttt{batch\_1} & 44 & {\ttfamily\raggedright 0, 3, 5, 6, 8, 9, 11, 17, 29, 32, 33, 36, 39, 40, 41, 44, 47, 49, 50, 52, 58, 66, 68, 71, 73, 74, 75, 78, 85, 93, 96, 97, 98, 99, 100, 104, 106, 113, 121, 122, 124, 125, 129, 136\par} \\
        \addlinespace[1pt]
        \texttt{batch\_2} & 38 & {\ttfamily\raggedright 2, 5, 8, 12, 15, 21, 27, 28, 29, 31, 32, 33, 34, 38, 41, 43, 50, 56, 57, 58, 59, 60, 64, 71, 72, 73, 75, 81, 96, 101, 102, 106, 113, 118, 121, 124, 125, 126\par} \\
        \addlinespace[1pt]
        \texttt{batch\_3} & 30 & {\ttfamily\raggedright 2, 4, 7, 9, 12, 13, 16, 21, 25, 29, 34, 35, 37, 39, 40, 49, 50, 51, 52, 55, 56, 59, 61, 71, 73, 75, 76, 79, 82, 102\par} \\
        \addlinespace[1pt]
        \texttt{batch\_4} & 40 & {\ttfamily\raggedright 2, 3, 5, 8, 9, 11, 13, 17, 18, 23, 25, 29, 38, 40, 46, 47, 50, 52, 55, 56, 59, 63, 65, 69, 75, 76, 77, 79, 80, 87, 88, 89, 90, 93, 97, 99, 102, 105, 107, 116\par} \\
        \addlinespace[1pt]
        \texttt{batch\_5} & 37 & {\ttfamily\raggedright 2, 8, 9, 12, 13, 14, 17, 18, 22, 26, 27, 31, 34, 36, 46, 51, 54, 55, 57, 58, 59, 61, 63, 66, 70, 78, 80, 81, 84, 89, 96, 99, 103, 104, 105, 109, 110\par} \\
        \addlinespace[1pt]
        \texttt{batch\_6} & 16 & {\ttfamily\raggedright 1, 5, 6, 8, 11, 13, 15, 16, 18, 21, 22, 23, 25, 28, 31, 33\par} \\
        \addlinespace[1pt]
        \texttt{batch\_7} & 61 & {\ttfamily\raggedright 5, 7, 10, 12, 14, 18, 22, 25, 28, 29, 31, 32, 35, 43, 46, 51, 55, 57, 60, 61, 63, 65, 67, 68, 75, 78, 79, 80, 81, 84, 86, 87, 88, 90, 91, 93, 94, 95, 97, 98, 107, 108, 112, 117, 121, 122, 124, 135, 137, 138, 141, 144, 145, 147, 148, 149, 150, 152, 155, 159, 161\par} \\
        \addlinespace[1pt]
        \texttt{batch\_8} & 79 & {\ttfamily\raggedright 1, 12, 13, 16, 17, 18, 20, 21, 22, 24, 26, 31, 32, 33, 34, 36, 38, 43, 53, 57, 60, 61, 62, 65, 70, 78, 79, 80, 83, 86, 87, 88, 91, 92, 93, 95, 96, 97, 98, 99, 107, 109, 110, 111, 114, 118, 119, 121, 125, 126, 128, 131, 132, 133, 137, 142, 143, 152, 155, 159, 163, 169, 172, 174, 175, 184, 187, 188, 196, 198, 202, 203, 207, 209, 213, 220, 224, 227, 234\par} \\
        \midrule
        \multicolumn{3}{@{}l}{\textbf{Val: 37 episodes}} \\
        \addlinespace[1pt]
        \texttt{batch\_1} & 9 & {\ttfamily\raggedright 4, 23, 35, 45, 67, 88, 89, 112, 133\par} \\
        \addlinespace[1pt]
        \texttt{batch\_2} & 4 & {\ttfamily\raggedright 7, 51, 63, 66\par} \\
        \addlinespace[1pt]
        \texttt{batch\_3} & 5 & {\ttfamily\raggedright 19, 33, 41, 90, 92\par} \\
        \addlinespace[1pt]
        \texttt{batch\_4} & 5 & {\ttfamily\raggedright 7, 14, 27, 71, 104\par} \\
        \addlinespace[1pt]
        \texttt{batch\_5} & 1 & {\ttfamily\raggedright 95\par} \\
        \addlinespace[1pt]
        \texttt{batch\_6} & 1 & {\ttfamily\raggedright 0\par} \\
        \addlinespace[1pt]
        \texttt{batch\_7} & 5 & {\ttfamily\raggedright 16, 104, 111, 116, 154\par} \\
        \addlinespace[1pt]
        \texttt{batch\_8} & 7 & {\ttfamily\raggedright 2, 8, 19, 28, 42, 50, 148\par} \\
        \midrule
        \multicolumn{3}{@{}l}{\textbf{Test: 91 episodes}} \\
        \addlinespace[1pt]
        \texttt{batch\_1} & 14 & {\ttfamily\raggedright 14, 15, 22, 25, 30, 31, 37, 46, 48, 59, 77, 90, 111, 114\par} \\
        \addlinespace[1pt]
        \texttt{batch\_2} & 10 & {\ttfamily\raggedright 11, 14, 19, 39, 48, 84, 100, 109, 116, 119\par} \\
        \addlinespace[1pt]
        \texttt{batch\_3} & 6 & {\ttfamily\raggedright 0, 23, 38, 65, 111, 113\par} \\
        \addlinespace[1pt]
        \texttt{batch\_4} & 9 & {\ttfamily\raggedright 12, 16, 19, 20, 26, 28, 34, 91, 98\par} \\
        \addlinespace[1pt]
        \texttt{batch\_5} & 6 & {\ttfamily\raggedright 11, 24, 32, 43, 106, 111\par} \\
        \addlinespace[1pt]
        \texttt{batch\_6} & 3 & {\ttfamily\raggedright 2, 17, 35\par} \\
        \addlinespace[1pt]
        \texttt{batch\_7} & 20 & {\ttfamily\raggedright 11, 15, 21, 27, 33, 37, 40, 45, 49, 52, 53, 72, 73, 77, 89, 110, 114, 139, 157, 164\par} \\
        \addlinespace[1pt]
        \texttt{batch\_8} & 23 & {\ttfamily\raggedright 0, 4, 9, 14, 15, 37, 39, 45, 71, 74, 75, 76, 101, 113, 122, 123, 136, 173, 182, 189, 190, 204, 229\par} \\
        \midrule
        \textbf{Total} & \textbf{473} & \\
        \bottomrule
    \end{tabular*}
\end{table}
\clearpage

\section{Real-World Navigation}
\label{sec:real-world-navigation}

We examine whether \textit{NavInOne} can perform sequential multi-object navigation in a real indoor environment.
We deploy the model from the main experiments on a Galbot G1 robot without real-world fine-tuning, using the same task protocol and runtime configuration for autonomous execution.
We allow up to five attempts per task, stopping at the first success.
As shown in Table~\ref{tab:real-world-success}, \textit{NavInOne} completes 30\% of the ten tasks on the first attempt, 80\% within two attempts, and 90\% within five.
Fig.~\ref{fig:real-world-rollouts} shows nine selected successful rollouts with two to four goals, including navigation between rooms and a return to a previously visited room.
Both the quantitative results and the observed trajectories support zero-shot transfer to real-world sequential multi-object navigation.

\begin{table}[H]
    \centering
    \captionsetup{skip=4pt}
    \caption{Task success by attempt on the Galbot G1. Letters identify rollouts in Fig.~\ref{fig:real-world-rollouts}.}
    \label{tab:real-world-success}
    \small
    \begin{tabular*}{0.78\linewidth}{@{\extracolsep{\fill}}lccccc@{}}
        \toprule
        Attempt & 1 & 2 & 3 & 4 & 5 \\
        \midrule
        Rollouts first completed & (a)--(c) & (e)--(i) & --- & (d) & --- \\
        Tasks completed so far & 3/10 & 8/10 & 8/10 & 9/10 & 9/10 \\
        Cumulative success rate & 30\% & 80\% & 80\% & 90\% & 90\% \\
        \bottomrule
    \end{tabular*}
\end{table}

\begin{figure}[H]
    \centering
    \begingroup
    \input{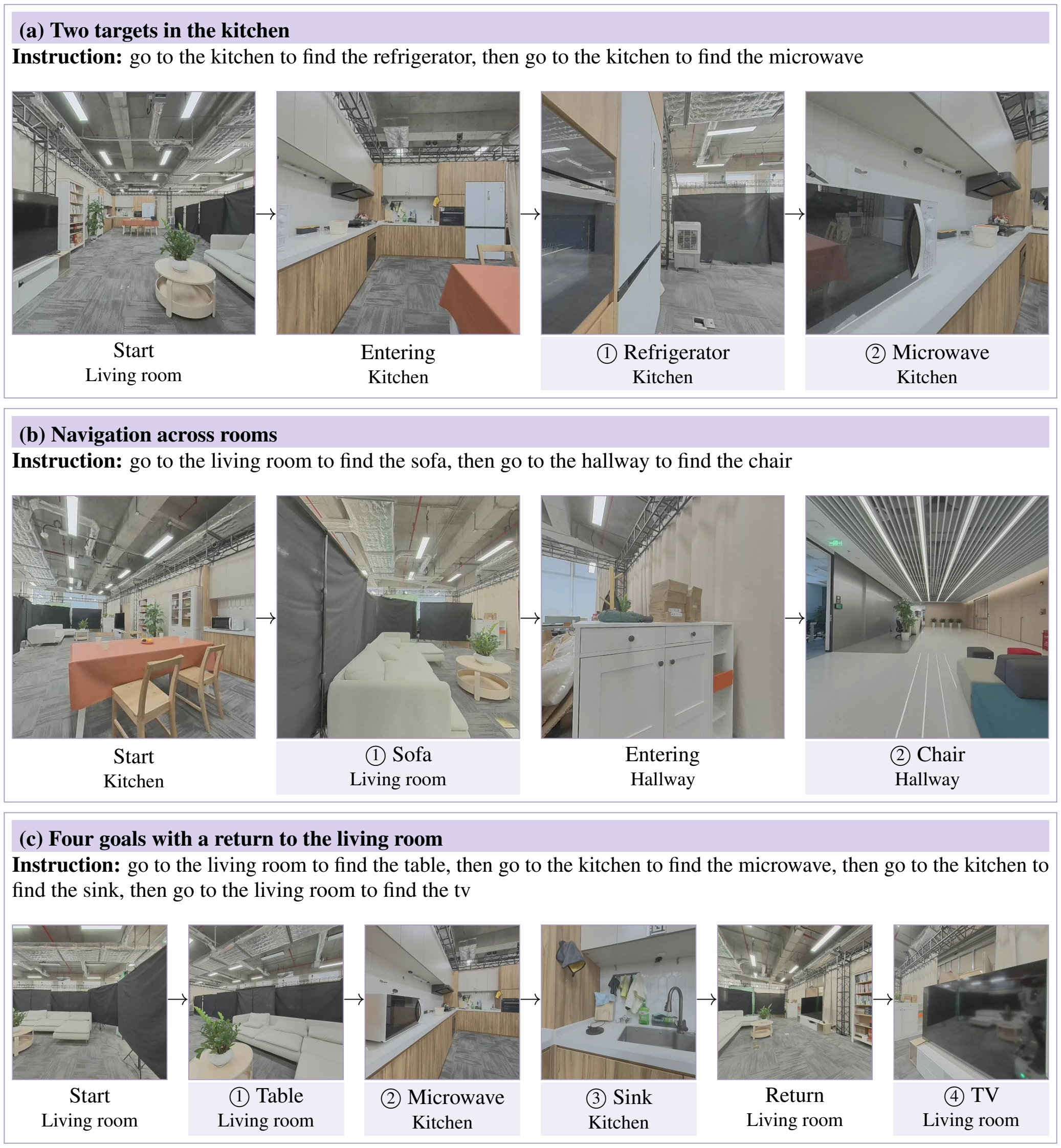}

    \resizebox{0.78\linewidth}{!}{%
    \begin{minipage}{0.88\linewidth}
    \rwrow{(a) Two targets in the kitchen}{%
        go to the kitchen to find the refrigerator, then go to the kitchen to find the microwave
    }{%
        \rwframe{0.235}{e1_01}{Start}{Living room}{white}%
        \rwarrow{50pt}%
        \rwframe{0.235}{e1_02}{Entering}{Kitchen}{white}%
        \rwarrow{50pt}%
        \rwframe{0.235}{e1_03}{\rwgoal{1} Refrigerator}{Kitchen}{rwlabel}%
        \rwarrow{50pt}%
        \rwframe{0.235}{e1_04}{\rwgoal{2} Microwave}{Kitchen}{rwlabel}%
    }

    \rwrow{(b) Navigation across rooms}{%
        go to the living room to find the sofa, then go to the hallway to find the chair
    }{%
        \rwframe{0.235}{e2_01}{Start}{Kitchen}{white}%
        \rwarrow{50pt}%
        \rwframe{0.235}{e2_02}{\rwgoal{1} Sofa}{Living room}{rwlabel}%
        \rwarrow{50pt}%
        \rwframe{0.235}{e2_03}{Entering}{Hallway}{white}%
        \rwarrow{50pt}%
        \rwframe{0.235}{e2_04}{\rwgoal{2} Chair}{Hallway}{rwlabel}%
    }

    \rwrow{(c) Four goals with a return to the living room}{%
        go to the living room to find the table, then go to the kitchen to find the microwave, then go to the kitchen to find the sink, then go to the living room to find the tv
    }{%
        \rwframe{0.15}{e9_01}{Start}{Living room}{white}%
        \rwarrow{30pt}%
        \rwframe{0.15}{e9_02}{\rwgoal{1} Table}{Living room}{rwlabel}%
        \rwarrow{30pt}%
        \rwframe{0.15}{e9_03}{\rwgoal{2} Microwave}{Kitchen}{rwlabel}%
        \rwarrow{30pt}%
        \rwframe{0.15}{e9_04}{\rwgoal{3} Sink}{Kitchen}{rwlabel}%
        \rwarrow{30pt}%
        \rwframe{0.15}{e9_05}{Return}{Living room}{white}%
        \rwarrow{30pt}%
        \rwframe{0.15}{e9_06}{\rwgoal{4} TV}{Living room}{rwlabel}%
    }
    \end{minipage}}%
    \endgroup
    \caption{\textbf{Nine successful real-world rollouts of \textit{NavInOne}.} Tasks span two to four goals and include room revisits. Keyframes follow temporal order. Numbers mark goals, and unnumbered frames show starting views or transitions.}
    \label{fig:real-world-rollouts}
\end{figure}
\clearpage

\begin{figure}[H]
    \ContinuedFloat
    \centering
    \begingroup
    \input{sec/real_world_figure_style}

    \rwrow{(d) Two targets in the meeting room}{%
        go to the meeting room to find the tv, then go to the meeting room to find the plant
    }{%
        \rwframe{0.235}{meeting_room_01}{Start}{Hallway}{white}%
        \rwarrow{50pt}%
        \rwframe{0.235}{meeting_room_02}{Entering}{Meeting room}{white}%
        \rwarrow{50pt}%
        \rwframe{0.235}{meeting_room_03}{\rwgoal{1} TV}{Meeting room}{rwlabel}%
        \rwarrow{50pt}%
        \rwframe{0.235}{meeting_room_04}{\rwgoal{2} Plant}{Meeting room}{rwlabel}%
    }

    \rwrow{(e) Three goals across three rooms}{%
        go to the kitchen to find the sink, then go to the living room to find the table, then go to the hallway to find the sofa
    }{%
        \rwframe{0.235}{three_rooms_01}{Start}{Kitchen}{white}%
        \rwarrow{50pt}%
        \rwframe{0.235}{three_rooms_02}{\rwgoal{1} Sink}{Kitchen}{rwlabel}%
        \rwarrow{50pt}%
        \rwframe{0.235}{three_rooms_03}{\rwgoal{2} Table}{Living room}{rwlabel}%
        \rwarrow{50pt}%
        \rwframe{0.235}{three_rooms_04}{\rwgoal{3} Sofa}{Hallway}{rwlabel}%
    }

    \rwrow{(f) Three goals from the hallway to the meeting room}{%
        go to the hallway to find the chair, then go to the meeting room to find the table, then go to the meeting room to find the sofa
    }{%
        \rwframe{0.235}{hallway_meeting_01}{Start}{Living room}{white}%
        \rwarrow{50pt}%
        \rwframe{0.235}{hallway_meeting_02}{\rwgoal{1} Chair}{Hallway}{rwlabel}%
        \rwarrow{50pt}%
        \rwframe{0.235}{hallway_meeting_03}{\rwgoal{2} Table}{Meeting room}{rwlabel}%
        \rwarrow{50pt}%
        \rwframe{0.235}{hallway_meeting_04}{\rwgoal{3} Sofa}{Meeting room}{rwlabel}%
    }
    \endgroup
    \caption[]{\textbf{Selected successful real-world rollouts of \textit{NavInOne} (continued).} Keyframes follow temporal order. Numbered labels indicate the instructed goal order, and intervening observations are omitted.}
    \label{fig:real-world-rollouts-continued}
\end{figure}
\clearpage

\begin{figure}[H]
    \ContinuedFloat
    \centering
    \begingroup
    \input{sec/real_world_figure_style}

    \rwrow{(g) From the meeting room to the living room}{%
        go to the meeting room to find the chair, then go to the hallway to find the sofa, then go to the living room to find the tv
    }{%
        \rwframe{0.235}{meeting_to_living_01}{Start}{Meeting room}{white}%
        \rwarrow{50pt}%
        \rwframe{0.235}{meeting_to_living_02}{\rwgoal{1} Chair}{Meeting room}{rwlabel}%
        \rwarrow{50pt}%
        \rwframe{0.235}{meeting_to_living_03}{\rwgoal{2} Sofa}{Hallway}{rwlabel}%
        \rwarrow{50pt}%
        \rwframe{0.235}{meeting_to_living_04}{\rwgoal{3} TV}{Living room}{rwlabel}%
    }

    \rwrow{(h) Four goals in four rooms}{%
        go to the kitchen to find the chair, then go to the living room to find the bookshelf, then go to the hallway to find the chair, then go to the meeting room to find the plant
    }{%
        \rwframe{0.183}{four_rooms_01}{Start}{Kitchen}{white}%
        \rwarrow{39pt}%
        \rwframe{0.183}{four_rooms_02}{\rwgoal{1} Chair}{Kitchen}{rwlabel}%
        \rwarrow{39pt}%
        \rwframe{0.183}{four_rooms_03}{\rwgoal{2} Bookshelf}{Living room}{rwlabel}%
        \rwarrow{39pt}%
        \rwframe{0.183}{four_rooms_04}{\rwgoal{3} Chair}{Hallway}{rwlabel}%
        \rwarrow{39pt}%
        \rwframe{0.183}{four_rooms_05}{\rwgoal{4} Plant}{Meeting room}{rwlabel}%
    }

    \rwrow{(i) Returning to the hallway}{%
        go to the hallway to find the sofa, then go to the kitchen to find the refrigerator, then go to the meeting room to find the plant, then go to the hallway to find the chair
    }{%
        \rwframe{0.183}{hallway_return_01}{Start}{Meeting room}{white}%
        \rwarrow{39pt}%
        \rwframe{0.183}{hallway_return_02}{\rwgoal{1} Sofa}{Hallway}{rwlabel}%
        \rwarrow{39pt}%
        \rwframe{0.183}{hallway_return_03}{\rwgoal{2} Refrigerator}{Kitchen}{rwlabel}%
        \rwarrow{39pt}%
        \rwframe{0.183}{hallway_return_04}{\rwgoal{3} Plant}{Meeting room}{rwlabel}%
        \rwarrow{39pt}%
        \rwframe{0.183}{hallway_return_05}{\rwgoal{4} Chair}{Hallway}{rwlabel}%
    }
    \endgroup
    \caption[]{\textbf{Selected successful real-world rollouts of \textit{NavInOne} (continued).} Keyframes follow temporal order. Numbered labels indicate the instructed goal order, and intervening observations are omitted.}
    \label{fig:real-world-rollouts-final}
\end{figure}

\clearpage

\section{Limitations and Future Work}
\label{sec:limitations}

DFS exploration trajectories provide useful supervision for search before target discovery and yield better navigation performance than shortest-path demonstrations.
More explicit use of target semantics and spatial structure could make these demonstrations more efficient.
An open challenge is to construct semantically guided exploration trajectories that prioritize target-relevant regions and preserve spatial experience for subsequent searches without substantially increasing manual semantic annotation costs.

In our evaluation on \textit{LHPR-VLN-114}, \textit{NavInOne} outperforms the advanced closed-source models GPT-5.6 Sol and Claude Opus 5 in navigation performance and achieves end-to-end speedups of 2.76$\times$ and 2.67$\times$, respectively.
Despite these gains, it makes more model calls per episode than either baseline.
Future work will focus on reducing these calls by combining related predictions and reusing previous judgments.
Raising the maximum action chunk length could further reduce calls, but the actual length must adapt to the current observations and available memory.
The challenge is to determine how many consecutive actions this information can reliably support, extending each chunk as far as possible while retaining opportunities to incorporate new observations and correct errors.

\clearpage
\section{Region Topology Annotations}
\label{sec:region-topology-atlas}

\begin{figure}[H]
    \centering
    \includegraphics[width=\linewidth]{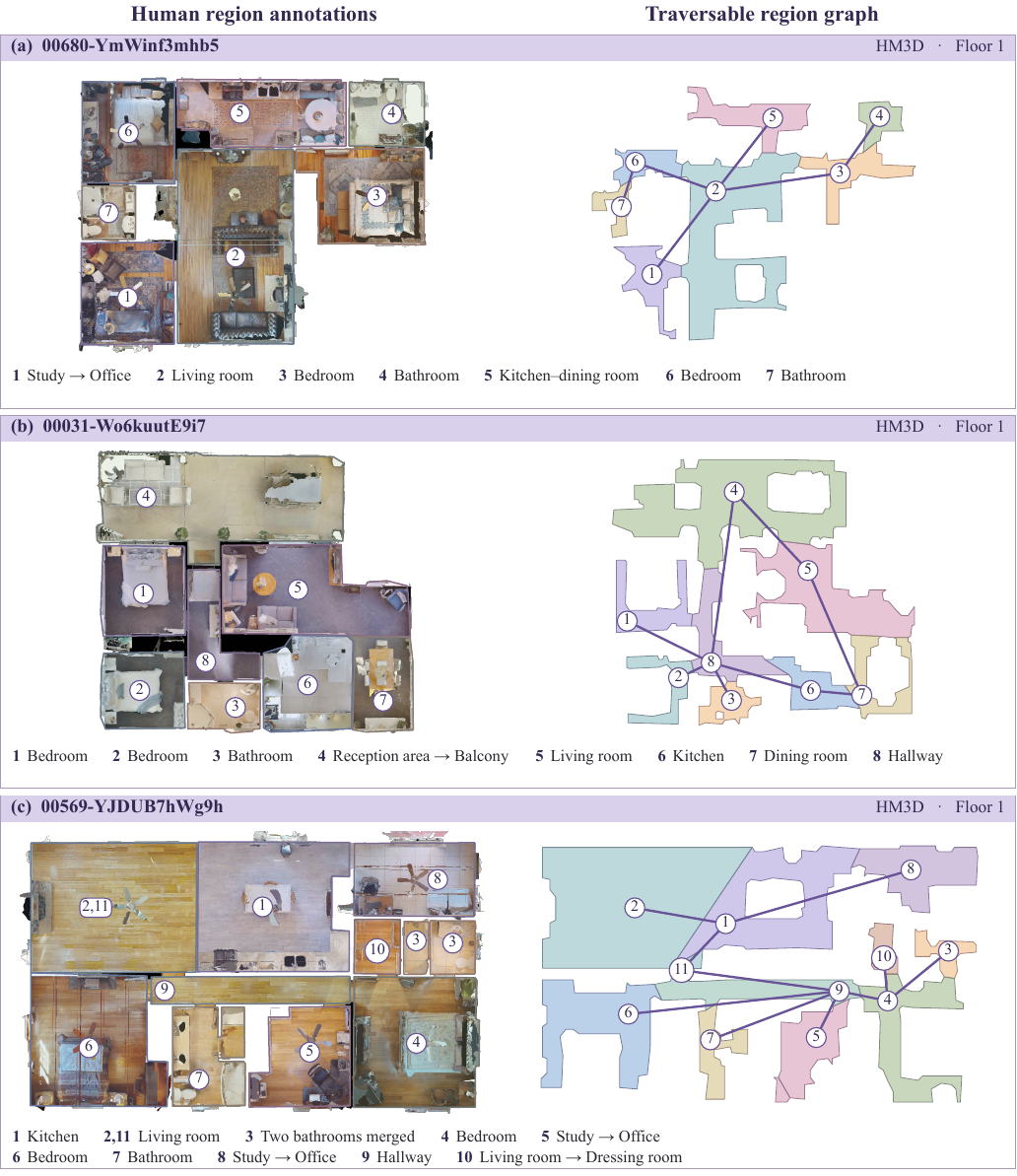}
    \caption{\textbf{Region topology annotations for three HM3D training scenes.} Left, polygons outline manually annotated regions. Right, lines connect adjacent regions on the navigation mesh. The key gives the original and final category labels where they differ. In (c), two hand-drawn bathrooms map to node~3.}
    \label{fig:region-topology-atlas}
\end{figure}

\clearpage
\begin{figure}[H]
    \ContinuedFloat
    \centering
    \includegraphics[width=\linewidth]{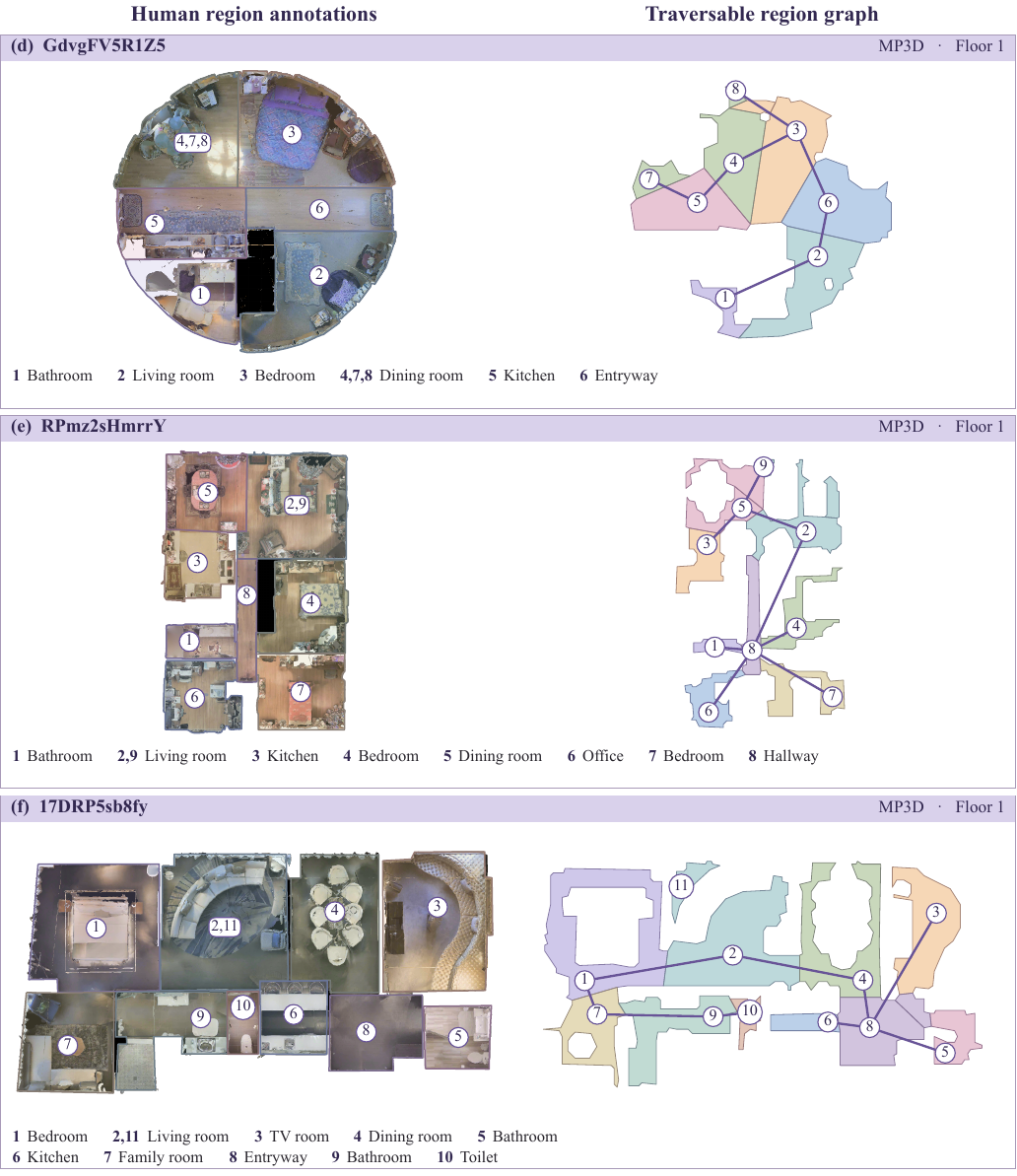}
    \caption[]{\textbf{Region topology annotations for three MP3D training scenes.} Both views show the same floor at the same scale. Grouped IDs mark a single hand-drawn region that splits into several nodes on the navigation mesh. In (f), node~11 has no traversable neighbor.}
    \label{fig:region-topology-atlas-continued}
\end{figure}

\clearpage
\section{Qualitative Trajectory Comparisons}
\label{sec:qualitative-trajectories}

\begingroup
\newcommand{\trajectorycase}[2]{%
    \begin{minipage}{0.86\linewidth}
        {\small\bfseries Case #1}\par\vspace{1pt}%
        \includegraphics[width=\linewidth]{figures/qualitative_trajectories/case_#2.pdf}%
    \end{minipage}\par}
\begin{figure}[H]
    \centering
    \trajectorycase{1}{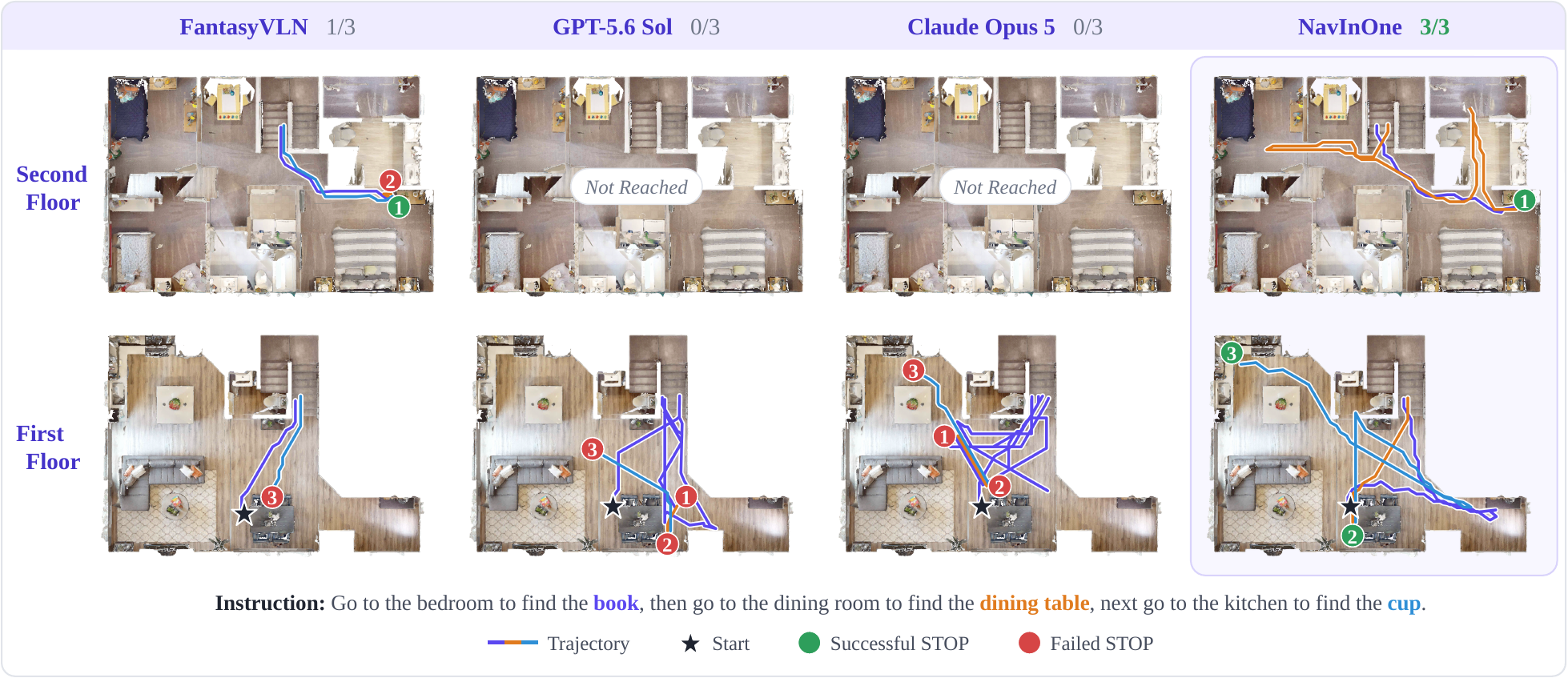}\vspace{4pt}
    \trajectorycase{2}{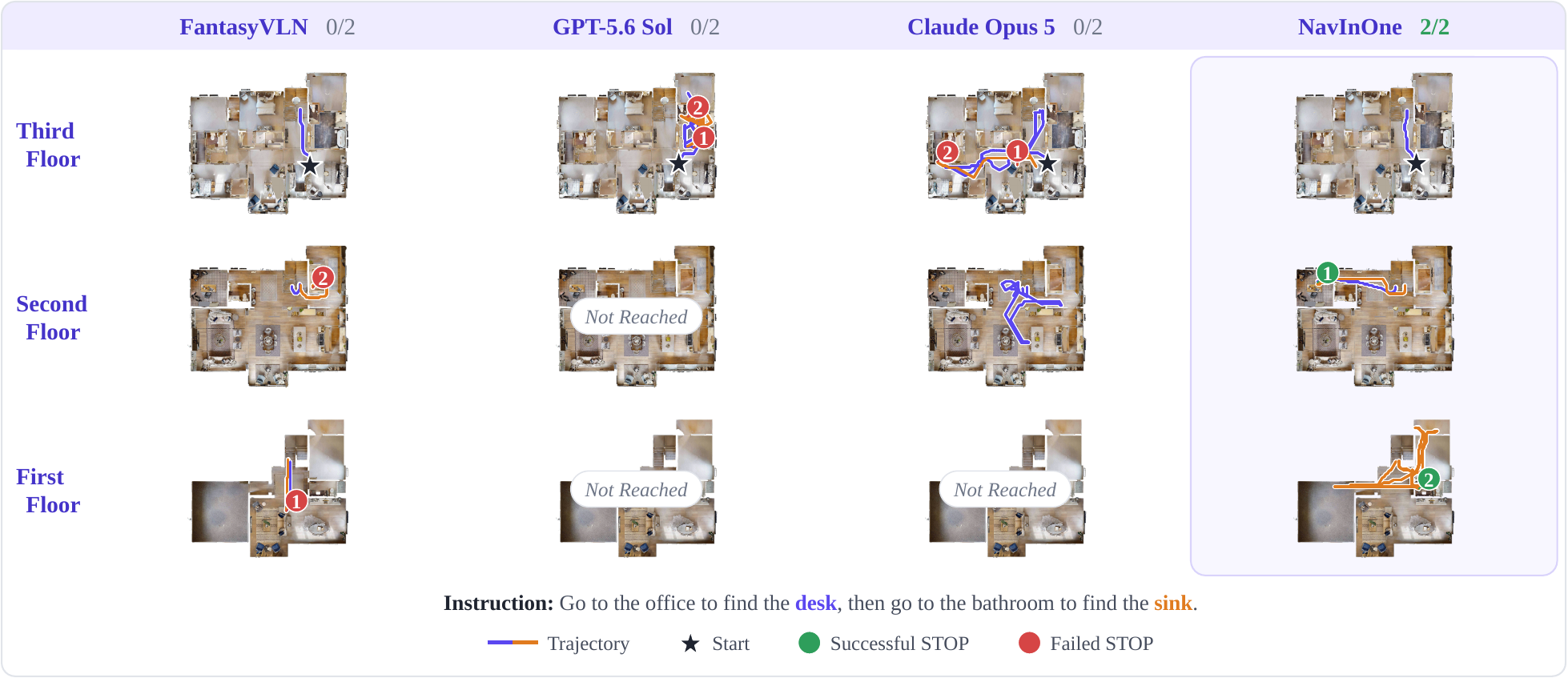}\vspace{4pt}
    \trajectorycase{3}{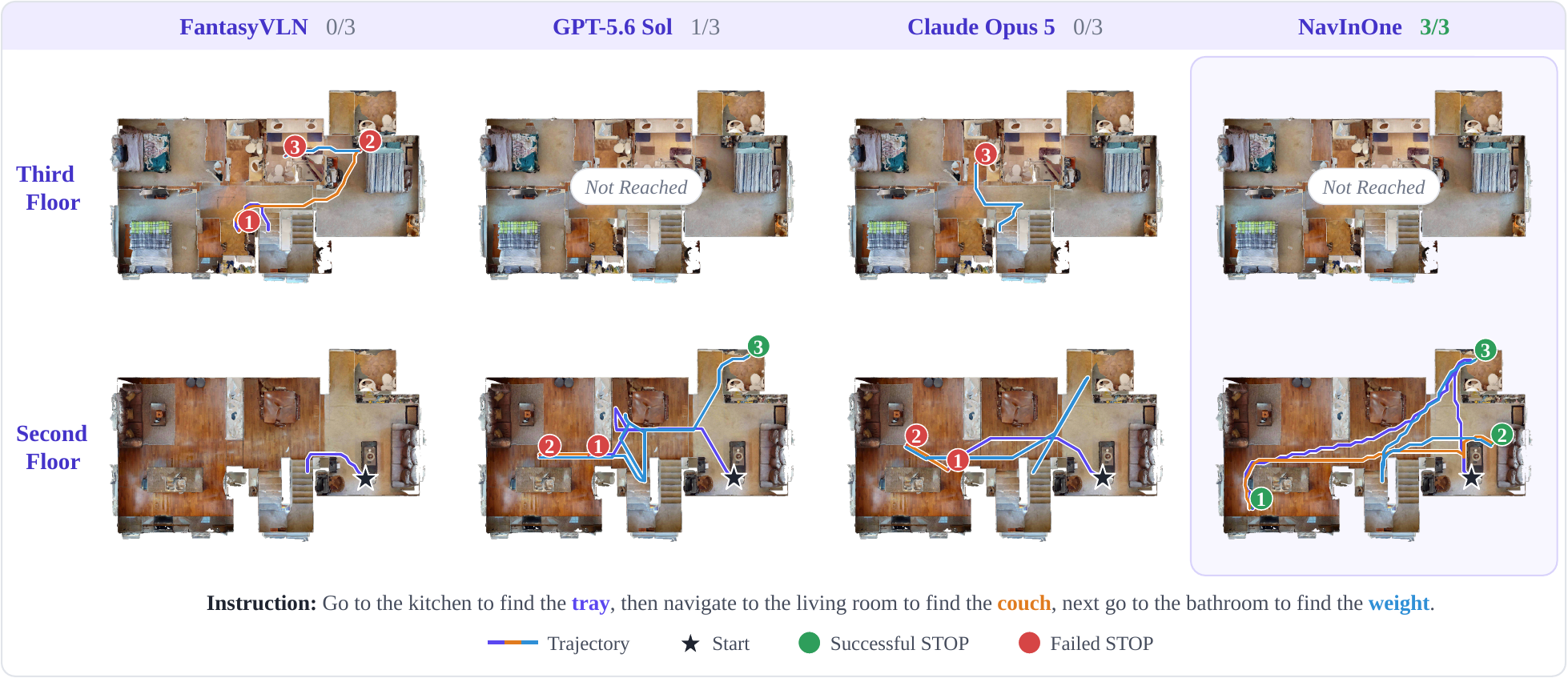}
    \caption{\textbf{Top-down navigation trajectories, cases 1--3 of 10.} Case~1 is also shown in Fig.~\ref{fig:topdown-trajectories}. Each column shows one method's trajectory for the same instruction. The fraction above each column gives the number of goals reached out of the total requested.}
    \label{fig:all-qualitative-trajectories}
\end{figure}

\clearpage
\begin{figure}[H]
    \ContinuedFloat
    \centering
    \trajectorycase{4}{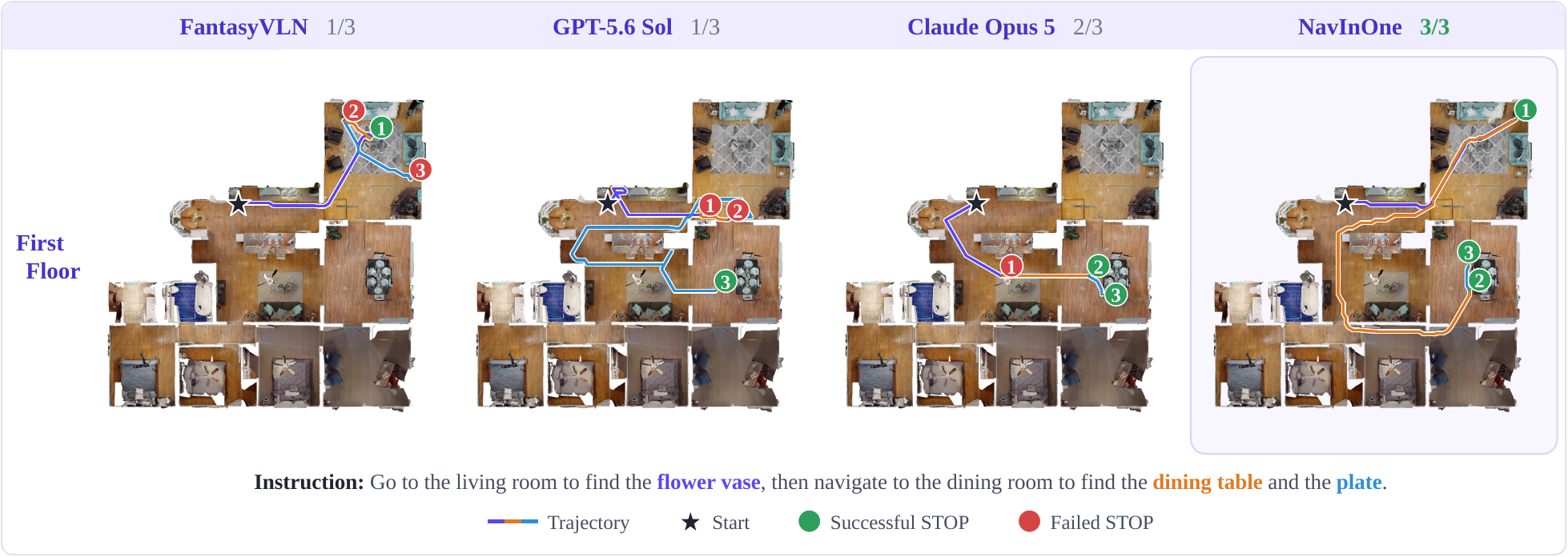}\vspace{4pt}
    \trajectorycase{5}{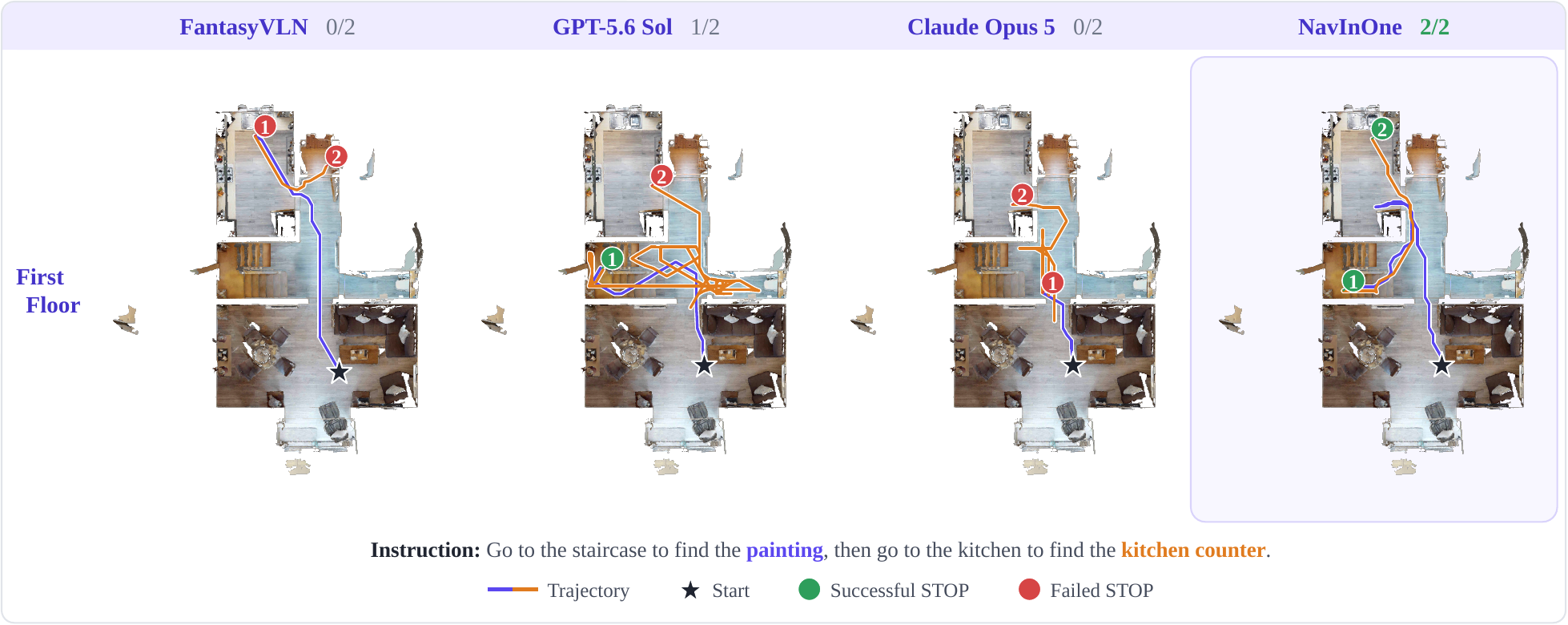}\vspace{4pt}
    \trajectorycase{6}{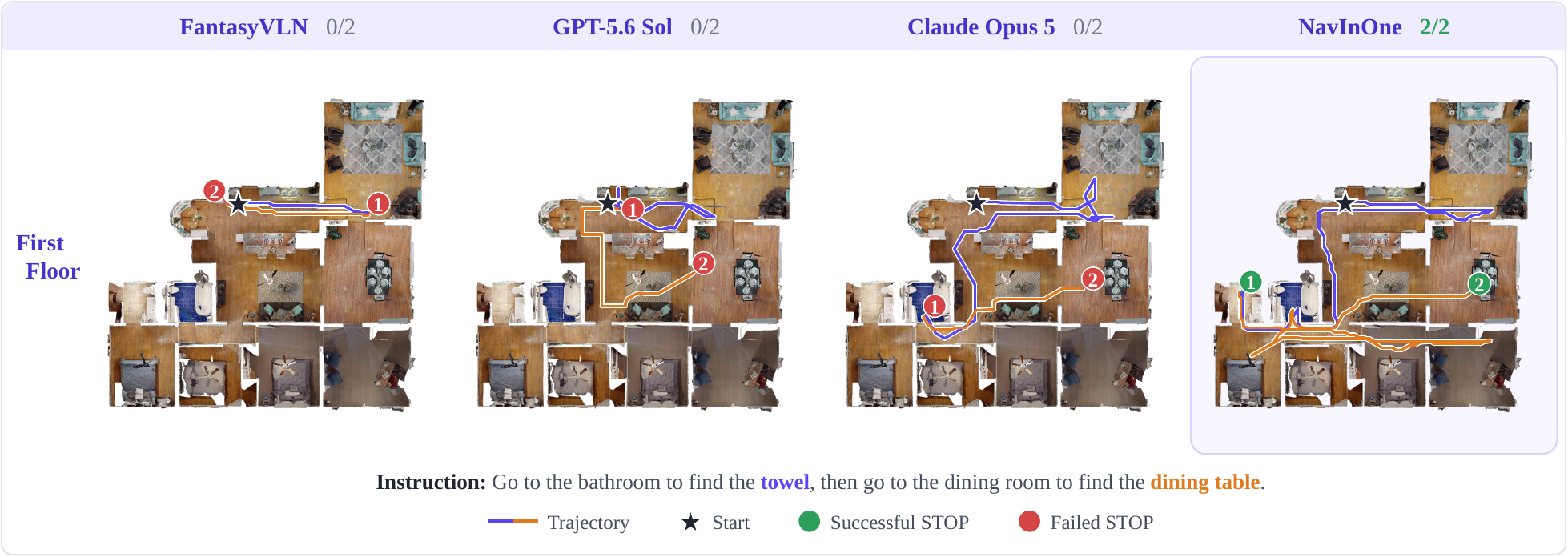}
    \caption[]{\textbf{Top-down navigation trajectories, cases 4--6 of 10.}}
\end{figure}

\clearpage
\begin{figure}[H]
    \ContinuedFloat
    \centering
    \trajectorycase{7}{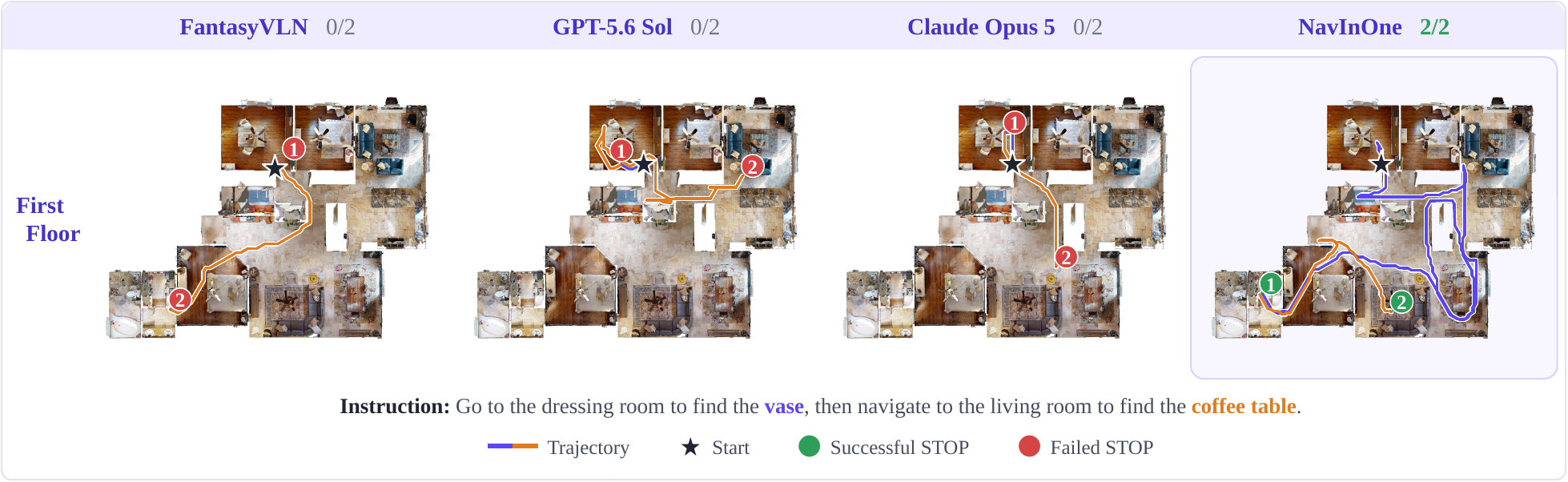}\vspace{4pt}
    \trajectorycase{8}{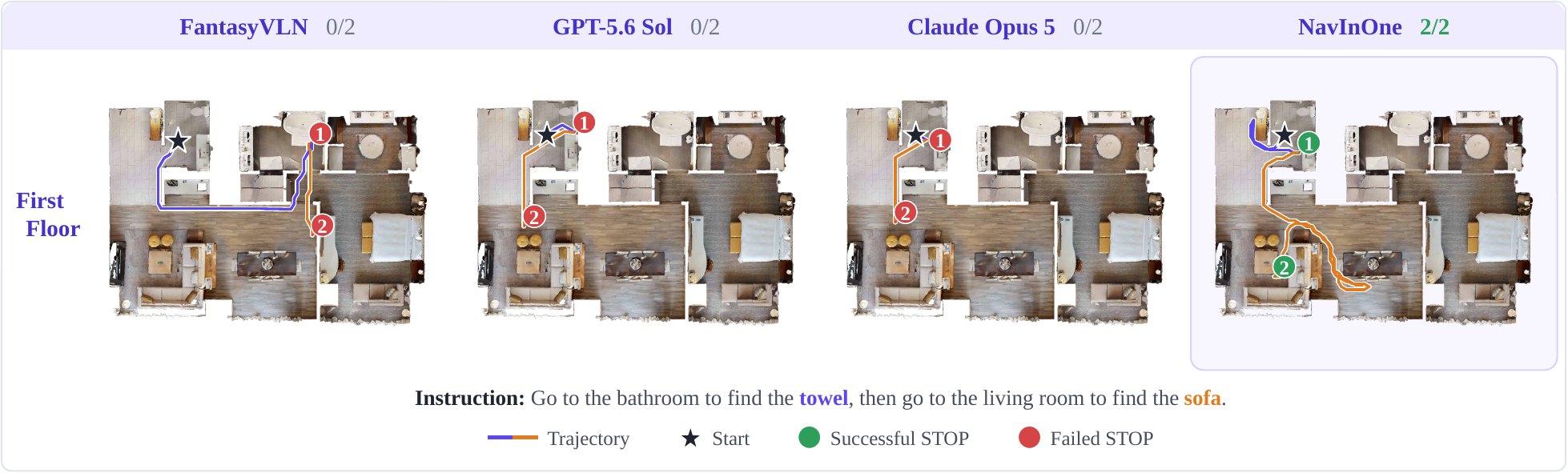}\vspace{4pt}
    \trajectorycase{9}{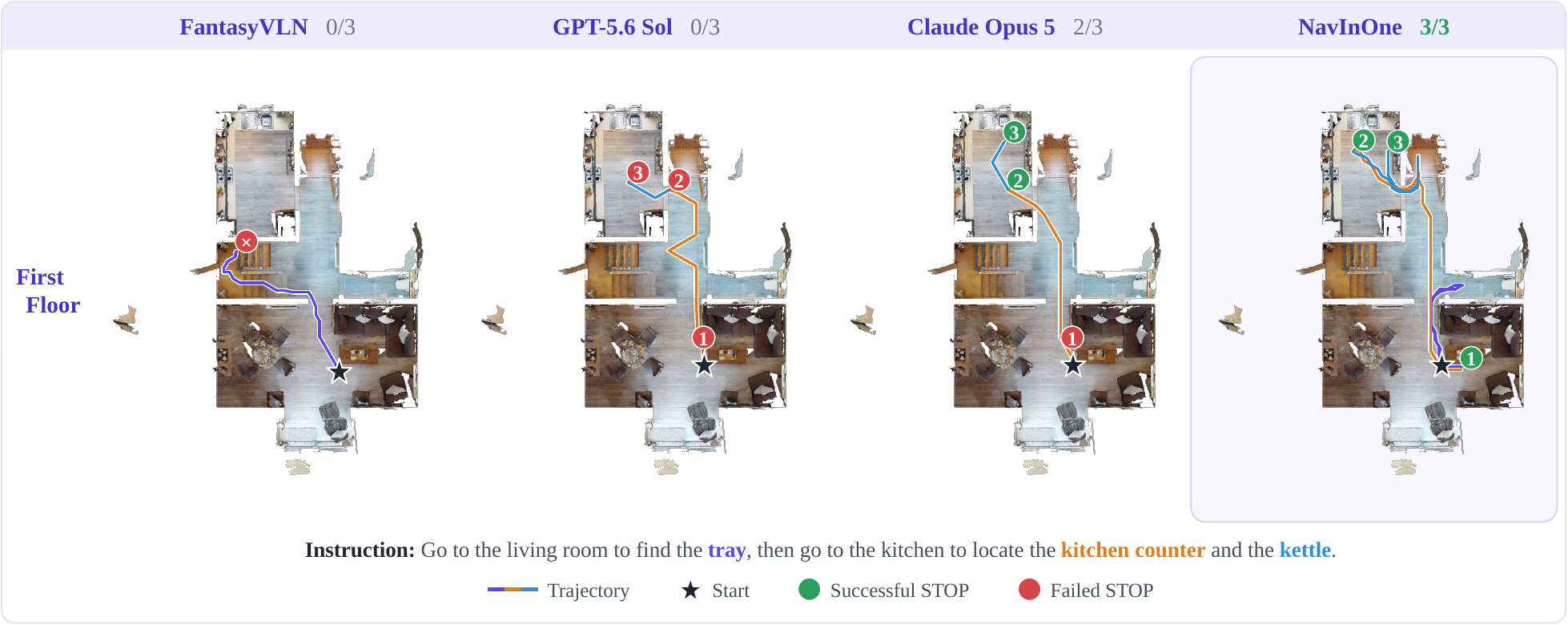}\vspace{4pt}
    \trajectorycase{10}{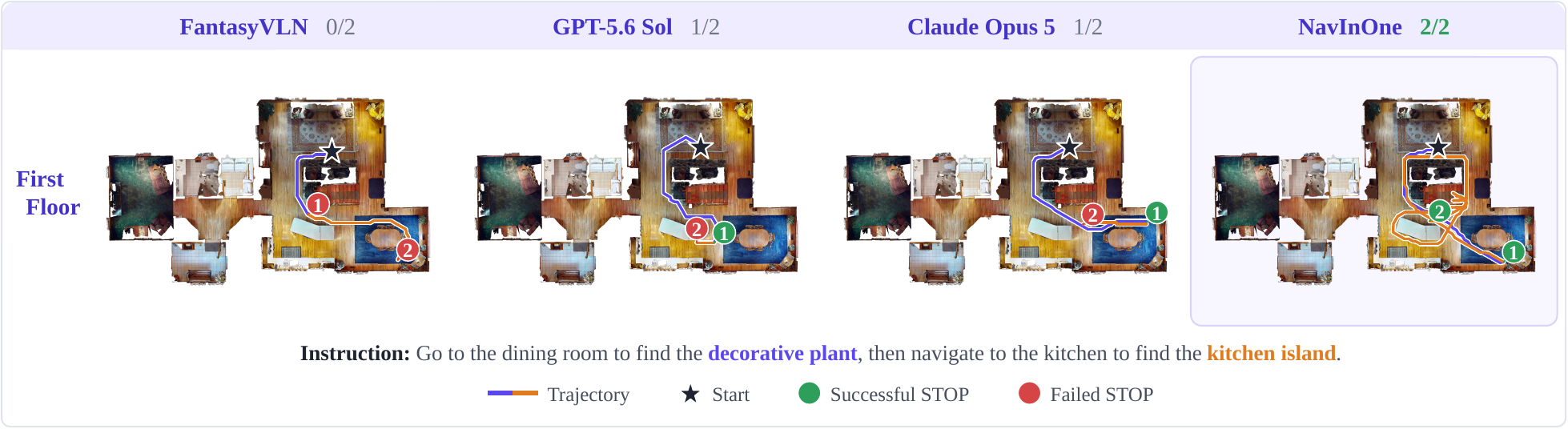}
    \caption[]{\textbf{Top-down navigation trajectories, cases 7--10 of 10.}}
\end{figure}
\endgroup

\end{document}